\documentclass{article}

\usepackage{microtype}
\usepackage{graphicx}
\usepackage{subcaption}
\usepackage{booktabs} 

\usepackage{hyperref}

\usepackage[preprint]{icml2027}
\hypersetup{pdfsubject={}}

\usepackage{amsmath}
\usepackage{amssymb}
\usepackage{mathtools}
\usepackage{amsthm}

\usepackage[capitalize,noabbrev]{cleveref}

\theoremstyle{plain}

\theoremstyle{definition}

\theoremstyle{remark}

\usepackage[textsize=tiny]{todonotes}

\usepackage{tikz}
\usetikzlibrary{arrows.meta}
\definecolor{pcpanel}{RGB}{253,240,240}
\definecolor{fpcpanel}{RGB}{237,246,255}
\definecolor{diagramblue}{RGB}{24,52,86}

\usepackage{array}

\icmltitlerunning{Fenchel Predictive Coding: Accelerating Inference through Pathway Separation}

\begin{document}

\twocolumn[
  \icmltitle{Fenchel Predictive Coding: Accelerating Inference through Pathway Separation}

  \begin{icmlauthorlist}
    \icmlauthor{Guangjian Zhao}{ustc}
    \icmlauthor{Zhuo Liu}{ustc}
    \icmlauthor{Yibo Lu}{ustc}
    \icmlauthor{Tao Chen}{ustc}
  \end{icmlauthorlist}

  \icmlaffiliation{ustc}{School of Microelectronics, University of Science and Technology of China, Hefei, Anhui, China}
  \icmlcorrespondingauthor{Tao Chen}{tchen@ustc.edu.cn}

  \icmlkeywords{Predictive Coding, Fenchel Duality, Biologically Plausible Learning, Inference Optimization}

  \vskip 0.3in
]



\printAffiliationsAndNotice{}  

\begin{abstract}
Predictive coding (PC) is a biologically inspired approach
to neural network learning driven by local prediction errors.
Its iterative inference, however, converges slowly, which limits
learning performance in deep networks.
We identify the coupling of forward predictions and backward
error feedback through a shared neural-state update pathway
as a source of this slowdown.
In this work, we introduce Fenchel predictive coding (Fenchel-PC).
Its inference dynamics follow from an equivalent Fenchel
saddle-point formulation of the PC free energy.
These local dynamics separate the forward and backward
pathways, which accelerates inference while retaining PC's
structural simplicity and biological plausibility.
Inference experiments demonstrate an approximately tenfold
or greater reduction in iteration count relative to PC.
With the same number of inference steps as PC, Fenchel-PC
achieves higher classification accuracy across multiple
datasets and deep network architectures.
\end{abstract}

\section{Introduction}

Predictive coding (PC) is a brain-inspired framework for neural
inference and learning, in which prediction errors coordinate
hierarchical information processing
\citep{rao1999predictive,friston2005theory,bastos2012canonical,
SALVATORI2026108161}.
PC formulates inference and learning as minimization of
a free energy built from layerwise prediction errors.
Neural states are updated iteratively to reduce the free energy,
after which synaptic weights are adjusted according to local
Hebbian-like plasticity rules
\citep{friston2009predictive,bogacz2017tutorial,
whittington2017approximation,millidge2023iclr-theoretical}.
This scheme lets both state inference and weight learning
rely on local signals.
It also permits parallel updates at different layers within each phase
\citep{whittington2017approximation,millidge2022predictive,
NEURIPS2022_f9f54762,millidge2023iclr-theoretical}.
PC can reduce interference among layerwise weight updates
by adjusting neural activity based on the target output,
while also offering advantages
for online and continual learning, learning from limited data,
and learning in non-stationary environments
\citep{NEURIPS2022_26f5a4e2,NEURIPS2022_c13d5a10,
song2024inferring}.

Despite these advantages, PC remains hard to apply to deep networks:
its iterative inference converges slowly \citep{ICLR2025_581df42e}.
A common explanation points to PC's local, parallel inference updates.
Supervisory signals must propagate layer by layer from the output
toward the input, with small inference step sizes attenuating
these signals at each stage
\citep{goemaere2026epc,casnici2026acceleratedpredictivecodingnetworks,
mohammadi2026errorhighwaysscalingpredictive}.
Some methods shorten these paths by computing gradients globally
\citep{goemaere2026epc}
or by adding cross-layer feedback connections
\citep{casnici2026acceleratedpredictivecodingnetworks,
mohammadi2026errorhighwaysscalingpredictive}.
They improve training efficiency and performance,
but the nonlocal computations weaken PC's biological plausibility.
Other methods modify the inference objective or equilibrium
conditions
\citep{seely2026augmentedlagrangianpredictivecoding,ha2026stable},
which can compromise PC's distinct learning benefits
\citep{song2024inferring}.

Slow convergence in PC, we argue, arises not only from local
communication. It also arises from coupling forward and backward
signals through a shared pathway.
To address this coupling, we introduce Fenchel predictive coding
(Fenchel-PC).
Fenchel duality rewrites convex terms using dual variables,
yielding an equivalent saddle-point formulation
\citep{Fenchel_1949,bauschke:hal-01517477}.
We apply this reformulation to the PC free energy.
On this basis, we construct dynamics that separate forward state
propagation and backward error propagation into distinct pathways.
Spectral analysis explains why this separation accelerates convergence.
Fenchel-PC preserves PC's equilibrium neural states, local
interactions, and structural simplicity.
Experiments on deep networks show that Fenchel-PC reduces
the number of inference steps to convergence by a factor
of approximately ten or more relative to PC.

\textbf{Our contributions}
\begin{itemize}
  \item We introduce Fenchel-PC, which expresses the PC free energy
  in an equivalent Fenchel dual form.
  We construct dynamics that separate forward state propagation
  and backward error propagation into distinct pathways.
  Fenchel-PC preserves PC's equilibrium neural states
  and local computational structure, while requiring
  the same forward and feedback matrix--vector products.

  \item We analyze the dynamical spectra of PC and Fenchel-PC.
  In PC, shared neural state updates couple forward and
  backward propagation, which can produce an ill-conditioned
  dynamics matrix and slow inference.
  Fenchel-PC reshapes the spectrum of the inference dynamics,
  leading to faster convergence.

  \item We empirically demonstrate that Fenchel-PC reduces
  the number of inference steps required for convergence
  by approximately a factor of ten or more compared with PC
  in deep networks.
  Through experiments across multiple datasets and network
  architectures, we show that Fenchel-PC improves
  classification accuracy over PC in deep networks.
\end{itemize}

\begin{figure*}[t]
\centering

\resizebox{0.90\textwidth}{!}{%
\begin{tikzpicture}[
    state/.style={
        circle,
        draw=diagramblue,
        line width=0.80pt,
        minimum size=7.8mm,
        inner sep=0pt,
        font=\Large
    },
    dyn/.style={
        -{Latex[length=2.0mm,width=1.6mm]},
        draw=diagramblue,
        line width=0.75pt,
        shorten <=1.1pt,
        shorten >=1.1pt
    },
    alg/.style={
        dyn,
        dashed,
        dash pattern=on 2.4pt off 1.8pt
    },
    title/.style={font=\bfseries\LARGE},
    formula/.style={font=\Large}
]

\def\vsep{2pt}
\def\dsep{2pt}

\def\drawnodes#1{%
    \node[state] (#1x)  at (1.14,4.96) {$x$};
    \node[state] (#1z1) at (3.06,4.96) {$z_1$};
    \node[state] (#1z2) at (4.98,4.96) {$z_2$};
    \node[state] (#1z3) at (6.90,4.96) {$z_3$};
    \node[state] (#1y)  at (8.82,4.96) {$y$};

    \node[state] (#1e1) at (3.06,3.04) {$\epsilon_1$};
    \node[state] (#1e2) at (4.98,3.04) {$\epsilon_2$};
    \node[state] (#1e3) at (6.90,3.04) {$\epsilon_3$};
    \node[state] (#1e4) at (8.82,3.04) {$\epsilon_4$};
}

\def\verticalpair#1#2{%
    \draw[alg]
        ([xshift=\vsep]#1.south)
        --
        ([xshift=\vsep]#2.north);
    \draw[dyn]
        ([xshift=-\vsep]#2.north)
        --
        ([xshift=-\vsep]#1.south);
}

\def\diagonalpair#1#2{%
    \draw[alg]
        ([shift={(45:\dsep)}]#1.south east)
        --
        ([shift={(45:\dsep)}]#2.north west);
    \draw[dyn]
        ([shift={(225:\dsep)}]#2.north west)
        --
        ([shift={(225:\dsep)}]#1.south east);
}

\begin{scope}
    \path[fill=pcpanel,rounded corners=5.5mm]
        (0,-0.6) rectangle (10.21,6.60);

    \drawnodes{p}

    \node[title] at (5.105,6.02) {PC};

    \draw[alg] (px.south east) -- (pe1.north west);

    \verticalpair{pz1}{pe1}
    \verticalpair{pz2}{pe2}
    \verticalpair{pz3}{pe3}

    \diagonalpair{pz1}{pe2}
    \diagonalpair{pz2}{pe3}
    \diagonalpair{pz3}{pe4}

    \draw[alg] (py.south) -- (pe4.north);

    \node[formula] at (5.105,1.6)
        {$\displaystyle
        F=
        \frac12\sum_{i=1}^{L-1}
        \left\|z_i-\mu_i\right\|^2
        +\mathcal{L}(\hat y,y)
        $};

    \node[formula,anchor=west] at (1.78,0.1)
        {$\displaystyle
        \dot z_i=-\nabla_{z_i}F
        $};

    \node[formula,anchor=east] at (8.42,0.1)
        {$\displaystyle
        \epsilon_i=z_i-\mu_i
        $};
\end{scope}

\begin{scope}[xshift=11.80cm]
    \path[fill=fpcpanel,rounded corners=5.5mm]
        (0,-0.6) rectangle (10.21,6.60);

    \drawnodes{f}

    \node[title] at (5.105,6.02) {Fenchel-PC};

    \draw[dyn] (fx.east)  -- (fz1.west);
    \draw[dyn] (fz1.east) -- (fz2.west);
    \draw[dyn] (fz2.east) -- (fz3.west);

    \draw[dyn] (fe1.north) -- (fz1.south);
    \draw[dyn] (fe2.north) -- (fz2.south);
    \draw[dyn] (fe3.north) -- (fz3.south);

    \draw[dyn] (fe2.north west) -- (fz1.south east);
    \draw[dyn] (fe3.north west) -- (fz2.south east);

    \draw[dyn] (fe2.west) -- (fe1.east);
    \draw[dyn] (fe3.west) -- (fe2.east);
    \draw[dyn] (fe4.west) -- (fe3.east);

    \diagonalpair{fz3}{fe4}
    \draw[alg] (fy.south) -- (fe4.north);

    \node[formula] at (5.105,1.6)
        {$\displaystyle
        G=
        \sum_{i=1}^{L-1}
        \epsilon_i^\top
        \left(z_i-\mu_i-\frac12\epsilon_i\right)
        +\mathcal{L}(\hat y,y)
        $};

    \node[formula,anchor=west] at (0.98,0.1)
        {$\displaystyle
        \dot z_i=
        -\frac12\nabla_{z_i}G
        -\nabla_{\epsilon_i}G
        $};

    \node[formula,anchor=east] at (9.23,0.1)
        {$\displaystyle
        \dot\epsilon_i=-\nabla_{z_i}G
        $};
\end{scope}

\end{tikzpicture}%
}

\caption{
Inference pathways in PC (left)
and Fenchel-PC (right).
Solid arrows indicate dependencies in the state dynamics,
whereas dashed arrows indicate dependencies in error computations.
In PC, forward and backward propagation share
the neural state pathway.
Fenchel-PC separates forward state propagation
through neural states from backward error propagation
through error-neuron states.
}
\label{fig:pc_fenchel_pc}
\end{figure*}
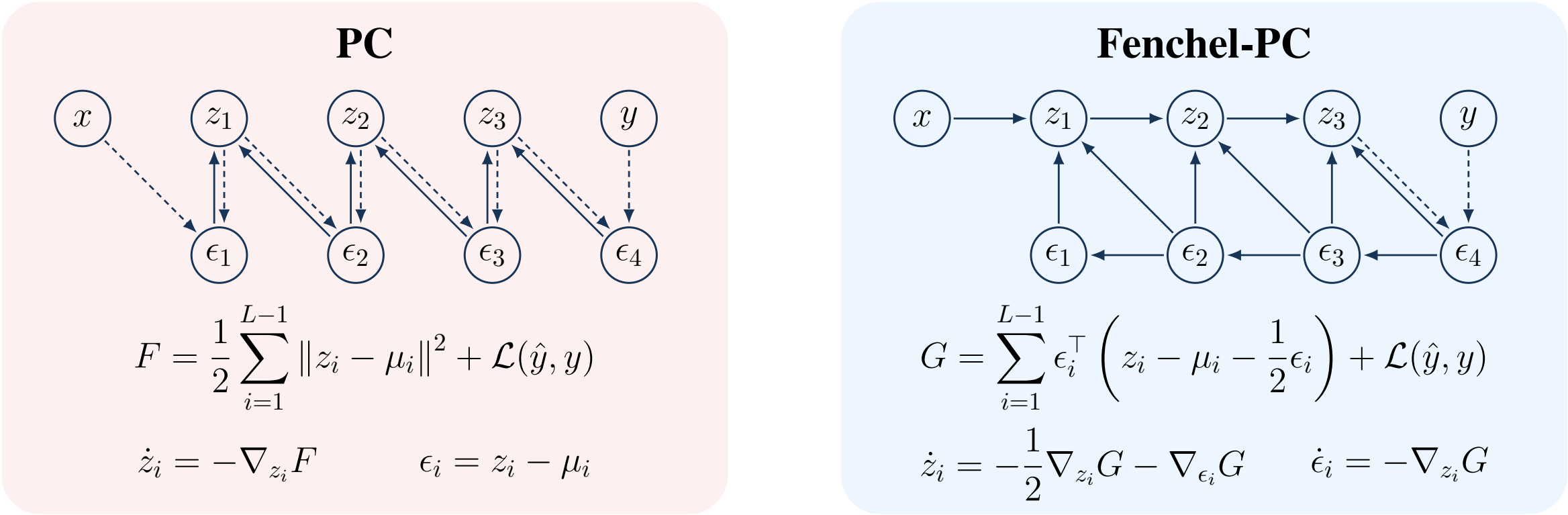

\section{Method}

\subsection{Predictive Coding}
\label{sec:pc}

Let us first review the conventional formulation
of predictive coding (PC).
Training in PC minimizes the free energy by alternating
between an inference phase that updates neural states
and a learning phase that updates synaptic weights.
Consider a network with layers $i=0,\ldots,L$, input $x$,
and target $y$.
The input is clamped at $z_0=x$, and the hidden neural states
$z_1,\ldots,z_{L-1}$ are initialized by a feedforward pass.
Each layer predicts the state of the next layer.
The prediction is $\mu_i=f_i(W_i z_{i-1})$
(with biases omitted), where $W_i$ is the weight matrix
from layer $i-1$ to layer $i$ and $f_i$ is an elementwise
activation function.
The network output is $\hat{y}=\mu_L$.
The PC free energy combines squared prediction errors
at the hidden layers with the output loss:
\begin{equation}
F
=
\frac{1}{2}
\sum_{i=1}^{L-1}
\lVert z_i-\mu_i\rVert_2^2
+
\mathcal{L}(\hat{y},y),
\label{eq:pc_energy}
\end{equation}
where $\mathcal{L}$ denotes the output loss.
Error neurons encode prediction errors and provide local
signals for state updates and synaptic plasticity
\citep{bastos2012canonical,whittington2017approximation}.
The error-neuron states $\epsilon_i$ are computed algebraically as follows.
\begin{equation}
\begin{aligned}
\epsilon_i
&=z_i-\mu_i,
&& i=1,\ldots,L-1,\\
\epsilon_L
&=-\nabla_{\hat{y}}\mathcal{L}(\hat{y},y).
\end{aligned}
\label{eq:pc_error}
\end{equation}

During inference, the weights remain fixed and the hidden states
follow gradient descent on $F$:
\begin{equation}
\dot{z}_i
=
-\nabla_{z_i}F
=
-\epsilon_i
+
W_{i+1}^{\top}
\bigl[\epsilon_{i+1}\odot f_{i+1}'(W_{i+1}z_i)\bigr],
\label{eq:pc_continuous}
\end{equation}
where $\odot$ denotes elementwise multiplication.
The term $-\epsilon_i$ pulls $z_i$ toward its prediction
$\mu_i$, while the feedback term adjusts $z_i$ according
to the error in the next layer.
We discretize these dynamics using forward Euler with
step size $\eta>0$.
Each inference step updates all hidden states simultaneously.

After $T$ inference steps, the neural states are held fixed.
The weights are then updated along the negative gradient
of the free energy:
\begin{equation}
\Delta W_i
=
-\eta_W\nabla_{W_i}F
=
\eta_W
\bigl[\epsilon_i\odot f_i'(W_i z_{i-1})\bigr]
z_{i-1}^{\top},
\label{eq:pc_weight}
\end{equation}
where $\eta_W>0$ is the weight learning rate.
The neural-state updates involve only adjacent layers,
while weight updates use local pre- and postsynaptic quantities.

\subsection{Fenchel Predictive Coding}
\label{sec:fenchel_representation}

During PC inference, the hidden error-neuron state $\epsilon_i$
is computed algebraically from the current neural state $z_i$
and its prediction $\mu_i$.
This leaves $z_i$ as the only independent dynamical variable
at each hidden layer, so forward and backward propagation share
the same pathway through $z_i$.
To separate these pathways, Fenchel-PC treats the hidden
error-neuron states as independent dynamical variables
(see \cref{eq:fenchel_local_dynamics}).
We obtain this representation by applying Fenchel conjugacy
\citep{Fenchel_1949,Boyd_Vandenberghe_2004}
to the hidden-layer quadratic prediction-error terms
in the PC free energy, leaving the output loss unchanged:
\begin{equation}
G
=
\sum_{i=1}^{L-1}
\epsilon_i^\top
\left(
z_i-\mu_i-\frac12\epsilon_i
\right)
+
\mathcal L(\hat y,y),
\label{eq:fenchel_energy}
\end{equation}
Here, $\boldsymbol{z}=(z_1^\top,\ldots,z_{L-1}^\top)^\top$
collects the hidden neural states.
The vector $\boldsymbol{\epsilon}
=(\epsilon_1^\top,\ldots,\epsilon_{L-1}^\top)^\top$
collects the hidden error-neuron states, which serve as dual variables.

For any fixed $\boldsymbol{z}$, maximizing $G$ over
$\boldsymbol{\epsilon}$ gives the same hidden error-neuron
states as in PC,
\begin{equation}
\epsilon_i=z_i-\mu_i,
\qquad i=1,\ldots,L-1.
\label{eq:fenchel_maximizer}
\end{equation}
Substituting these values into $G$ recovers the PC free energy,
\begin{equation}
F(\boldsymbol{z})
=
\max_{\boldsymbol{\epsilon}}G(\boldsymbol{z},\boldsymbol{\epsilon}).
\label{eq:fenchel_equivalence}
\end{equation}
The PC inference problem therefore admits an equivalent
Fenchel saddle-point formulation,
\begin{equation}
\min_{\boldsymbol{z}}F(\boldsymbol{z})
=
\min_{\boldsymbol{z}}\max_{\boldsymbol{\epsilon}}G(\boldsymbol{z},\boldsymbol{\epsilon}).
\label{eq:fenchel_objective}
\end{equation}

At a stationary point of the saddle-point problem in
\cref{eq:fenchel_objective}, the following conditions hold
for $i=1,\ldots,L-1$:
\begin{equation}
\begin{aligned}
\nabla_{\epsilon_i}G
&=z_i-\mu_i-\epsilon_i=0,\\
\nabla_{z_i}G
&=\epsilon_i-W_{i+1}^\top
\left[
\epsilon_{i+1}\odot f_{i+1}'(W_{i+1}z_i)
\right]=0.
\end{aligned}
\label{eq:fenchel_stationarity}
\end{equation}
At a stationary point of the PC energy-minimization problem,
we likewise have
\begin{equation}
\begin{aligned}
\epsilon_i
&=z_i-\mu_i,\\
\nabla_{z_i}F
&=\epsilon_i-W_{i+1}^\top
\left[
\epsilon_{i+1}\odot f_{i+1}'(W_{i+1}z_i)
\right]=0.
\end{aligned}
\label{eq:pc_stationarity}
\end{equation}
The saddle-point formulation therefore preserves
PC's equilibrium neural states.

To separate the forward and backward pathways, we design
the following inference dynamics for the neural and
error-neuron states:
\begin{equation}
\dot z_i
=
-\frac12\nabla_{z_i}G-\nabla_{\epsilon_i}G,
\qquad
\dot\epsilon_i
=
-\nabla_{z_i}G.
\label{eq:fenchel_dynamics}
\end{equation}
We use spectral analysis to choose how the two gradients
are weighted in each state update
(Appendix~\ref{app:coupling_coefficients}).
Expanding the gradients gives the local dynamics
for the hidden layers $i=1,\ldots,L-1$:
\begin{equation}
\begin{aligned}
\dot z_i
&=
\mu_i-z_i+\frac12\epsilon_i
+\frac12W_{i+1}^\top
\bigl[
\epsilon_{i+1}\odot f_{i+1}'(W_{i+1}z_i)
\bigr],\\
\dot\epsilon_i
&=
-\epsilon_i+W_{i+1}^\top
\bigl[
\epsilon_{i+1}\odot f_{i+1}'(W_{i+1}z_i)
\bigr].
\end{aligned}
\label{eq:fenchel_local_dynamics}
\end{equation}
Figure~\ref{fig:pc_fenchel_pc} contrasts the shared pathway
in PC with the separate pathways in Fenchel-PC.
In Fenchel-PC, supervisory signals propagate backward
directly through error-neuron states, while neural states
remain driven by both forward predictions and local
error feedback.

The hidden neural states are initialized by a feedforward pass,
and the hidden error-neuron states are initialized to zero.
As in PC, we discretize \cref{eq:fenchel_local_dynamics}
using forward Euler with step size $\eta$, updating
the hidden neural states and error-neuron states simultaneously
at each inference step.
After $T$ inference steps, the states are held fixed
and the weights are updated according to
\begin{equation}
\Delta W_i
=
-\eta_W\nabla_{W_i}G
=
\eta_W
\bigl[\epsilon_i\odot f_i'(W_i z_{i-1})\bigr]
z_{i-1}^{\top}.
\label{eq:fenchel_weight}
\end{equation}
The resulting local weight update has the same form
as \cref{eq:pc_weight}, using the inferred error-neuron states
for the hidden layers.
Algorithms~\ref{alg:pc} and~\ref{alg:fenchel_pc}
compare the complete inference and learning procedures
of PC and Fenchel-PC.
Appendix~\ref{app:implementation} provides the core inference code.

At each inference step, the state updates use only current
quantities from the same or adjacent layers, preserving the
spatial and temporal locality that underlies PC's biological
plausibility.
Both Fenchel-PC state updates reuse the feedback term
in PC (\cref{eq:pc_continuous,eq:fenchel_local_dynamics}).
Fenchel-PC thus requires the same forward and feedback
matrix--vector products as PC, together with additional
elementwise operations, and has the same asymptotic
per-step computational complexity.

\begin{figure*}[t]
\noindent
\begin{minipage}[t]{\columnwidth}
\begin{algorithm}[H]
\caption{Predictive Coding}
\label{alg:pc}
\begin{algorithmic}[1]

\item[] \textit{Initialization}

\STATE \(z_0^{(k)} \gets x,\quad k=0,\ldots,T\)

\STATE \(z_i^{(0)} \gets \mu_i^{(0)}
\gets f_i(W_i z_{i-1}^{(0)})\)
\newline
\mbox{\(i=1,\ldots,L-1\) sequentially}

\STATE \(\epsilon_i^{(0)} \gets 0,\quad i=1,\ldots,L-1\)

\STATE \(\mu_L^{(0)} \gets f_L(W_L z_{L-1}^{(0)})\)

\STATE \(\epsilon_L^{(0)}
\gets -\nabla_{\mu_L^{(0)}}\mathcal{L}(\mu_L^{(0)},y)\)

\item[] \textit{Inference}

\FOR{\(k=0,\ldots,T-1\)}
    \FOR{\(i=1,\ldots,L-1\) in parallel}

        \STATE \(g_i^{(k)}
        \gets \epsilon_i^{(k)}
        -W_{i+1}^{\top}
        [\epsilon_{i+1}^{(k)}
        \odot f_{i+1}'(W_{i+1}z_i^{(k)})]\)

        \STATE \(z_i^{(k+1)}
        \gets z_i^{(k)}-\eta g_i^{(k)}\)

        \STATE \(\mu_i^{(k+1)}
        \gets f_i(W_i z_{i-1}^{(k+1)})\)

        \STATE \(\epsilon_i^{(k+1)}
        \gets z_i^{(k+1)}-\mu_i^{(k+1)}\)

    \ENDFOR

    \STATE \(\mu_L^{(k+1)}
    \gets f_L(W_L z_{L-1}^{(k+1)})\)

    \STATE \(\epsilon_L^{(k+1)}
    \gets -\nabla_{\mu_L^{(k+1)}}
    \mathcal{L}(\mu_L^{(k+1)},y)\)

\ENDFOR

\item[] \textit{Learning}

\FOR{\(i=1,\ldots,L\)}

    \STATE \(W_i
    \gets W_i+\eta_W
    [\epsilon_i^{(T)}
    \odot f_i'(W_i z_{i-1}^{(T)})]
    (z_{i-1}^{(T)})^{\top}\)

\ENDFOR

\end{algorithmic}
\end{algorithm}
\end{minipage}
\hfill
\begin{minipage}[t]{\columnwidth}
\begin{algorithm}[H]
\caption{Fenchel-PC}
\label{alg:fenchel_pc}
\begin{algorithmic}[1]

\item[] \textit{Initialization}

\STATE \(z_0^{(k)} \gets x,\quad k=0,\ldots,T\)

\STATE \(z_i^{(0)} \gets \mu_i^{(0)}
\gets f_i(W_i z_{i-1}^{(0)})\)
\newline
\mbox{\(i=1,\ldots,L-1\) sequentially}

\STATE \(\epsilon_i^{(0)} \gets 0,\quad i=1,\ldots,L-1\)

\STATE \(\mu_L^{(0)} \gets f_L(W_L z_{L-1}^{(0)})\)

\STATE \(\epsilon_L^{(0)}
\gets -\nabla_{\mu_L^{(0)}}\mathcal{L}(\mu_L^{(0)},y)\)

\item[] \textit{Inference}

\FOR{\(k=0,\ldots,T-1\)}
    \FOR{\(i=1,\ldots,L-1\) in parallel}

        \STATE \(g_i^{(k)}
        \gets \epsilon_i^{(k)}
        -W_{i+1}^{\top}
        [\epsilon_{i+1}^{(k)}
        \odot f_{i+1}'(W_{i+1}z_i^{(k)})]\)

        \STATE \textcolor{blue}{%
        \(z_i^{(k+1)}
        \gets z_i^{(k)}
        -\eta(z_i^{(k)}-\mu_i^{(k)}
        -\epsilon_i^{(k)}+\tfrac12 g_i^{(k)})\)}

        \STATE \(\mu_i^{(k+1)}
        \gets f_i(W_i z_{i-1}^{(k+1)})\)

        \STATE \textcolor{blue}{%
        \(\epsilon_i^{(k+1)}
        \gets \epsilon_i^{(k)}-\eta g_i^{(k)}\)}

    \ENDFOR

    \STATE \(\mu_L^{(k+1)}
    \gets f_L(W_L z_{L-1}^{(k+1)})\)

    \STATE \(\epsilon_L^{(k+1)}
    \gets -\nabla_{\mu_L^{(k+1)}}
    \mathcal{L}(\mu_L^{(k+1)},y)\)

\ENDFOR

\item[] \textit{Learning}

\FOR{\(i=1,\ldots,L\)}

    \STATE \(W_i
    \gets W_i+\eta_W
    [\epsilon_i^{(T)}
    \odot f_i'(W_i z_{i-1}^{(T)})]
    (z_{i-1}^{(T)})^{\top}\)

\ENDFOR

\end{algorithmic}
\end{algorithm}
\end{minipage}
\end{figure*}

\section{Spectral Analysis}
\label{sec:spectral_analysis}

\subsection{Spectral Analysis of PC}
\label{sec:pc_spectral}

To examine how the coupling between forward and backward
pathways affects convergence in deep networks,
we analyze PC's inference dynamics.
We consider linear networks with identity activation functions
$f_i(u)=u$ to allow an analytical treatment
\citep{NEURIPS2025_7ea5ad70,pmlr-v282-seely26a}.
With a squared-error output loss, we write the PC free energy
in matrix form over the stacked hidden states:
\begin{equation}
F(\boldsymbol{z})
=
\frac12\|B\boldsymbol{z}-b\|_2^2
+
\frac12\|y-A\boldsymbol{z}\|_2^2,
\label{eq:pc_matrix_energy}
\end{equation}
where $B$, $b$, and $A$ are given by
\begin{equation}
\begin{gathered}
B=
\begin{pmatrix}
I & 0 & \cdots & 0\\
-W_2 & I & \ddots & \vdots\\
0 & \ddots & \ddots & 0\\
0 & \cdots & -W_{L-1} & I
\end{pmatrix},
\qquad
b=
\begin{pmatrix}
W_1x\\
0\\
\vdots\\
0
\end{pmatrix},
\\
A=
\begin{pmatrix}
0 & \cdots & 0 & W_L
\end{pmatrix}.
\end{gathered}
\label{eq:pc_residual_matrices}
\end{equation}
The vector $B\boldsymbol{z}-b$ collects the prediction residuals
between adjacent layers, while $A\boldsymbol{z}$ gives
the output prediction.

To analyze convergence speed, we consider the state deviation
$\boldsymbol{v}=\boldsymbol{z}-\boldsymbol{z}^\star$, where $\boldsymbol{z}^\star$
denotes the equilibrium state.
The deviation satisfies
\begin{equation}
\dot{\boldsymbol{v}}=-S\boldsymbol{v},
\qquad
S=B^\top B+A^\top A.
\label{eq:pc_hessian_dynamics}
\end{equation}
The inference dynamics matrix $S$ coincides with
the state Hessian $\nabla_{\boldsymbol{z}}^2F$.
$B$ encodes forward predictions through $W_i$, while
$B^\top$ encodes backward error feedback through $W_i^\top$.
$B^\top B$ couples the forward and backward pathways
within the same neural state dynamics.
The eigenvalues of $B^\top B$ are the squared singular values of $B$.
This squaring can produce a large ratio between its largest
and smallest eigenvalues, making $B^\top B$ ill-conditioned.
This eigenvalue disparity can also leave $S$ ill-conditioned,
as observed by \citet{NEURIPS2025_7ea5ad70},
which substantially slows gradient descent
\citep{Boyd_Vandenberghe_2004}.
Specifically, the largest eigenvalue of $S$ constrains
the step size to be small enough for stability.
At such a step size, components of $\boldsymbol{v}$
corresponding to small eigenvalues decay slowly, thereby
slowing down inference.

\begin{figure*}[t]
  \centering
  \includegraphics[width=\textwidth]{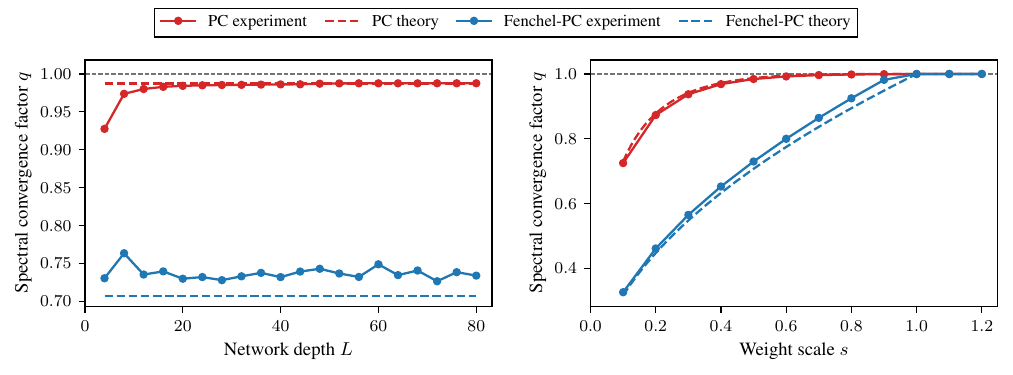}
  \caption{
    Optimal spectral convergence factors of PC and Fenchel-PC.
    Left: dependence on network depth $L$ at $s=0.5$.
    Right: dependence on weight scale $s$ at $L=20$.
    Solid lines with markers show numerical results, and
    dashed lines show the theoretical predictions from
    \cref{eq:pc_asymptotic_factor,eq:fenchel_asymptotic_factor}.
    Each numerical point is computed from a single network realization.
    For the tested settings with $s\geq1$, $q=1$ indicates
    that no positive Euler step size yields convergence
    for Fenchel-PC.
  }
  \label{fig:spectral_convergence}
\end{figure*}

The preceding analysis of pathway coupling is qualitative.
We now quantify the convergence rate under forward Euler updates.
Discretizing \cref{eq:pc_hessian_dynamics} with step size
$\eta>0$ gives
\begin{equation}
\boldsymbol{v}^{(k+1)}
=
(I-\eta S)\boldsymbol{v}^{(k)},
\label{eq:pc_euler_update}
\end{equation}
where $\boldsymbol{v}^{(k)}$ denotes the state deviation
after $k$ inference steps.
A component $v_\lambda^{(k)}$ of $\boldsymbol{v}^{(k)}$
corresponding to an eigenvalue $\lambda$ of $S$ satisfies
\begin{equation}
|v_\lambda^{(k)}|
=
|v_\lambda^{(0)}|\,|1-\eta\lambda|^k.
\label{eq:pc_error_decay}
\end{equation}
The largest value of $|1-\eta\lambda|$ over all eigenvalues
of $S$ determines the slowest decay among all components
of $\boldsymbol{v}$.
To identify the step size that yields the fastest convergence
of PC inference, we adopt the optimal spectral convergence
factor \citep{saad2003iterative}:
\begin{equation}
q_{\mathrm{PC}}^\star
=
\min_{\eta>0}
\max_{\lambda\in\sigma(S)}
|1-\eta\lambda|,
\label{eq:pc_optimal_spectral_factor}
\end{equation}
where $\sigma(S)$ denotes the spectrum of $S$, the set
of its eigenvalues.
A factor below one indicates convergence, and smaller values
imply faster asymptotic decay.

To obtain an analytical expression for this factor,
we consider the following ideal setting.
The networks have hidden width $n$ and fixed output dimension $n_L$.
For $l=2,\ldots,L$, the weight entries are sampled independently
as $(W_l)_{ab}\sim\mathcal N(0,s/n)$ and remain fixed
during inference.
Here, $s>0$ controls the scale of interlayer coupling through
$\mathbb E[W_lW_l^\top]=sI$.
We let $n$ and $L$ tend to infinity, taking the width limit
first and the depth limit second.
The resulting asymptotic prediction is
\begin{equation}
q_{\mathrm{PC}}^{\star,\infty}(s)
=
\frac{(s+8)\sqrt{s^2+8s}}
     {8+20s-s^2},
\qquad 0<s<1.
\label{eq:pc_asymptotic_factor}
\end{equation}
The derivation is provided in Appendix~\ref{app:pc_spectral}.

\subsection{Spectral Analysis of Fenchel-PC}
\label{sec:fenchel_spectral}

We then use spectral analysis to examine how separating the
forward and backward pathways affects convergence of Fenchel-PC.
Let $\boldsymbol{v}=\boldsymbol{z}-\boldsymbol{z}^\star$ and
$\boldsymbol{e}=\boldsymbol\epsilon-\boldsymbol\epsilon^\star$
denote deviations from equilibrium.
For a linear network with a squared-error output loss,
the dynamics in \cref{eq:fenchel_dynamics} give
\begin{equation}
\begin{pmatrix}
\dot{\boldsymbol{v}}\\
\dot{\boldsymbol{e}}
\end{pmatrix}
=
-M
\begin{pmatrix}
\boldsymbol{v}\\
\boldsymbol{e}
\end{pmatrix},
\label{eq:fenchel_matrix_updates}
\end{equation}
where the dynamics matrix is
\begin{equation}
M=
\begin{pmatrix}
B+\frac12A^\top A & \frac12B^\top-I\\[2pt]
A^\top A & B^\top
\end{pmatrix}.
\label{eq:fenchel_dynamics_matrix}
\end{equation}

By separating forward state propagation from backward error
propagation, Fenchel-PC allows $B$ and $B^\top$ to act on
neural-state and error-neuron-state deviations respectively.
This avoids the $B^\top B$ composition that can make
the PC dynamics matrix $S$ ill-conditioned.

Under the same assumptions as in
\cref{sec:pc_spectral}, the optimal spectral convergence factor
and the corresponding step size are
\begin{equation}
q_{\mathrm{FPC}}^{\star,\infty}(s)=\sqrt{s},
\qquad
\eta_{\mathrm{FPC}}^{\star,\infty}=1,
\label{eq:fenchel_asymptotic_factor}
\end{equation}
for $0<s<1$.
This factor is smaller than the PC factor in
\cref{eq:pc_asymptotic_factor} throughout this range.
For $s>1$, no positive Euler step size yields convergence
for Fenchel-PC.
The derivation is provided in Appendices~\ref{app:fenchel_spectral} and~\ref{app:spectral_scope}.

\begin{figure*}[t]
    \centering
    \includegraphics[width=\textwidth]
    {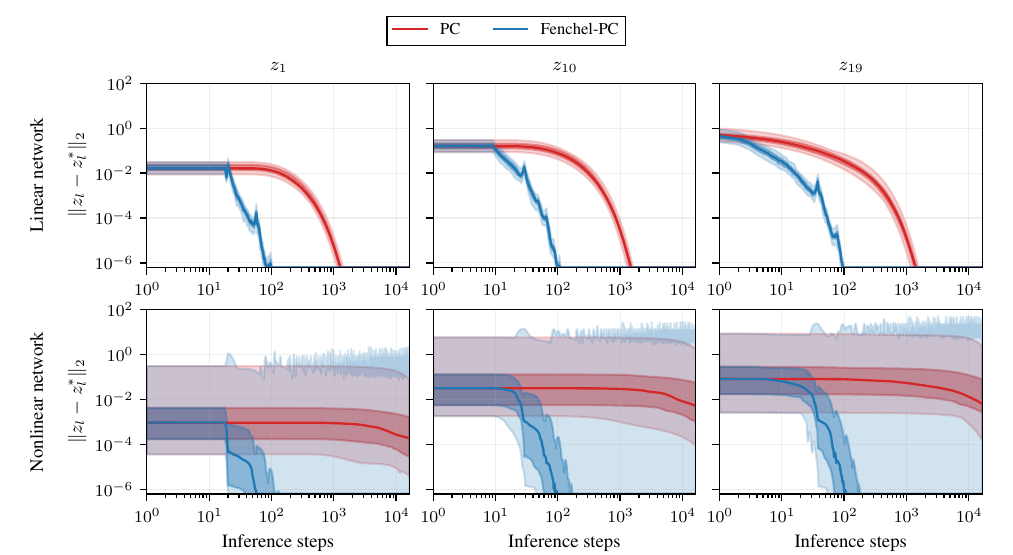}
    \caption{
    Layerwise inference convergence of PC and Fenchel-PC
    in 20-layer linear (top) and nonlinear (bottom) networks.
    From left to right, the columns show hidden layers near
    the input, in the middle of the network, and near the output.
    Solid curves show the median distance to PC's equilibrium states
    across 64 samples at each inference step; dark and light
    shaded regions indicate the interquartile range and the
    min--max range, respectively.
    }
    \label{fig:layerwise_convergence}
\end{figure*}

\begin{figure*}[t]
    \centering
    \includegraphics[width=\textwidth]
    {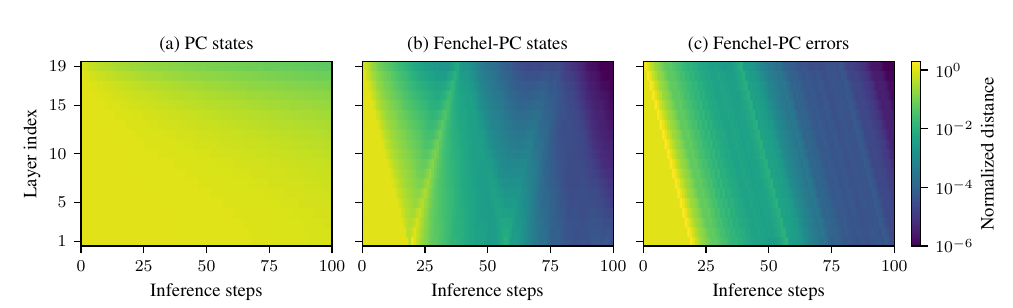}
    \caption{
    Normalized distances to equilibrium in a 20-layer
    linear network. Each value shows the median across
    64 samples at the corresponding inference step.
    (a) PC neural states.
    (b) Fenchel-PC neural states.
    (c) Fenchel-PC error-neuron states.
    }
    \label{fig:layerwise_heatmap}
\end{figure*}

\subsection{Numerical Validation of Spectral Predictions}
\label{sec:numerical_spectral}

We evaluate the spectral predictions for PC and Fenchel-PC
in randomly initialized linear multilayer perceptrons (MLPs).
The networks have input dimension $784$, $L-1$ hidden layers
of width $128$, and output dimension $10$.
Weight entries are sampled independently as
$(W_l)_{ab}\sim\mathcal N(0,s/n_{l-1})$, where $n_{l-1}$
is the preceding layer's width.
We compute the optimal spectral convergence factors from
the eigenvalues of the dynamics matrices $S$ and $M$.
The theoretical curves are given by
\cref{eq:pc_asymptotic_factor,eq:fenchel_asymptotic_factor}.

At $s=0.5$, PC's optimal spectral convergence factor grows
with network depth, approaching the theoretical prediction
(Figure~\ref{fig:spectral_convergence}, left).
Fenchel-PC maintains a smaller factor across the tested depths,
indicating faster asymptotic convergence than PC.
Its factor shows only modest fluctuations and remains
slightly above the theoretical prediction.

At $L=20$, the numerical results broadly follow the theoretical
predictions, with Fenchel-PC attaining smaller optimal spectral
convergence factors than PC throughout the tested range $0<s<1$
(Figure~\ref{fig:spectral_convergence}, right).
For the tested settings with $s\geq1$, no positive Euler
step size yields convergence for Fenchel-PC.
However, PC also exhibits an optimal spectral convergence
factor close to one in this regime, implying extremely
slow convergence.

\begin{table*}[t]
\centering
\caption{
Test accuracy (\%) of Fenchel-PC, PC, and BP,
reported as mean $\pm$ standard deviation over
five random seeds.
All results are Top-1 accuracies unless otherwise noted.
Bold indicates the highest reported mean in each row
for each loss function.
}
\label{tab:test_accuracy}
\small
\begin{tabular}{lcccccc}
\toprule
Loss
& \multicolumn{3}{c}{Mean Squared Error}
& \multicolumn{3}{c}{Cross-Entropy} \\
\cmidrule(lr){2-4}
\cmidrule(lr){5-7}
Training algorithm
& Fenchel-PC & PC & BP
& Fenchel-PC & PC & BP \\
\midrule

\multicolumn{7}{l}{MLP (4 layers)} \\
MNIST
& $98.28^{\pm 0.05}$
& $98.27^{\pm 0.03}$
& $\boldsymbol{98.31^{\pm 0.05}}$
& $98.03^{\pm 0.06}$
& $\boldsymbol{98.06^{\pm 0.07}}$
& $98.00^{\pm 0.05}$ \\
Fashion-MNIST
& $\boldsymbol{89.55^{\pm 0.19}}$
& $89.52^{\pm 0.07}$
& $89.50^{\pm 0.11}$
& $89.07^{\pm 0.19}$
& $\boldsymbol{89.08^{\pm 0.10}}$
& $89.06^{\pm 0.05}$ \\
\midrule

\multicolumn{7}{l}{VGG-5} \\
CIFAR-10
& $\boldsymbol{89.47^{\pm 0.12}}$
& $88.01^{\pm 0.09}$
& $\boldsymbol{89.47^{\pm 0.21}}$
& $87.57^{\pm 0.19}$
& $86.68^{\pm 0.29}$
& $\boldsymbol{87.96^{\pm 0.23}}$ \\
CIFAR-100 (Top-1)
& $57.65^{\pm 0.19}$
& $53.93^{\pm 1.59}$
& $\boldsymbol{66.28^{\pm 0.42}}$
& $60.83^{\pm 0.21}$
& $59.96^{\pm 0.23}$
& $\boldsymbol{61.10^{\pm 0.08}}$ \\
CIFAR-100 (Top-5)
& $81.66^{\pm 0.19}$
& $78.39^{\pm 1.36}$
& $\boldsymbol{85.36^{\pm 0.28}}$
& $85.74^{\pm 0.20}$
& $85.06^{\pm 0.04}$
& $\boldsymbol{85.83^{\pm 0.09}}$ \\
\midrule

\multicolumn{7}{l}{VGG-7} \\
CIFAR-100 (Top-1)
& $46.19^{\pm 0.14}$
& $38.92^{\pm 3.18}$
& $\boldsymbol{65.32^{\pm 0.21}}$
& $59.46^{\pm 0.12}$
& $56.75^{\pm 0.09}$
& $\boldsymbol{59.79^{\pm 0.16}}$ \\
CIFAR-100 (Top-5)
& $72.58^{\pm 0.37}$
& $67.62^{\pm 2.98}$
& $\boldsymbol{84.10^{\pm 0.25}}$
& $84.94^{\pm 0.12}$
& $83.11^{\pm 0.35}$
& $\boldsymbol{85.34^{\pm 0.16}}$ \\
\midrule

\multicolumn{7}{l}{ResNet-18} \\
CIFAR-100 (Top-1)
& $58.52^{\pm 0.33}$
& $36.63^{\pm 0.44}$
& $\boldsymbol{72.91^{\pm 0.26}}$
& $66.70^{\pm 0.29}$
& $46.98^{\pm 0.33}$
& $\boldsymbol{73.04^{\pm 0.25}}$ \\
CIFAR-100 (Top-5)
& $79.07^{\pm 0.28}$
& $65.36^{\pm 0.36}$
& $\boldsymbol{88.40^{\pm 0.24}}$
& $88.82^{\pm 0.19}$
& $74.70^{\pm 0.33}$
& $\boldsymbol{92.33^{\pm 0.07}}$ \\
\bottomrule
\end{tabular}
\end{table*}

\section{Experiments and Analysis}

\subsection{Inference Convergence and Signal Propagation}
\label{sec:inference_convergence}

We compared the convergence trajectories of PC and Fenchel-PC
in 20-layer linear and nonlinear fully connected networks
pretrained on MNIST.
The experimental protocol was adapted from \citet{goemaere2026epc}.
For each network, both methods used the same fixed weights
and initial neural states.
We measured the distances between the hidden-layer states
and PC's equilibrium states.
PC's equilibrium states were obtained by solving the equilibrium
equations in the linear case and by running PC for an extended
duration in the nonlinear case.
Detailed experimental settings are provided in Appendix~\ref{app:trajectory_setup}.

Figure~\ref{fig:layerwise_convergence} shows the distances
between hidden neural states and PC's equilibrium states
at layers near the input, in the middle of the network,
and near the output.
With a median distance threshold of $10^{-6}$,
Fenchel-PC requires approximately one-tenth as many inference
steps as PC in the linear network.
The acceleration is even more pronounced in the nonlinear
network: the median and quartiles of these distances
decrease rapidly under Fenchel-PC, whereas PC retains
substantially larger distances over the plotted iteration range.

In the linear network, Fenchel-PC converges to PC's equilibrium states for all 64 image samples.
In the nonlinear network, it converges to PC's equilibrium states for 57 of the 64 samples.
For the remaining 7 samples, the states oscillate persistently
and do not converge within the observed range.
The linear analysis in Section~\ref{sec:fenchel_spectral}
suggests an explanation for this behavior.
With the pathways separated, the dynamics matrix need not be
positive definite. Inference can then fail to converge at
large weight scales.
Despite these nonconvergent samples, Fenchel-PC can still
yield weight updates broadly aligned with PC's equilibrium
updates when run with a practical inference budget
(Appendix~\ref{app:sample_convergence}).

To examine the differences between the inference dynamics
of PC and Fenchel-PC, we tracked state and error deviations
across all hidden layers in the same linear network
(Figure~\ref{fig:layerwise_heatmap}).
PC shows gradual, diffusion-like propagation from the output
toward the input.
In Fenchel-PC, the error-neuron states show clear backward
propagation.
The neural-state dynamics combine forward propagation with
backward propagation driven by the error-neuron states.
Separating the forward and backward propagation pathways allows
signals to travel more efficiently through the network,
accelerating inference.
A sequential update variant that follows these propagation directions
can further reduce the number of inference steps
(Appendix~\ref{app:sequential_inference}).

\begin{table*}[t]
\centering
\caption{
Properties of PC-based learning methods.
Locality refers to inference updates.
$\checkmark$ and $\times$ indicate whether a property is preserved.
A dash denotes an inapplicable property or the absence
of auxiliary mechanisms.
}
\label{tab:method_properties}
\small
\begin{tabular*}{\textwidth}{
@{\extracolsep{\fill}}l
*{3}{>{\centering\arraybackslash}p{0.10\textwidth}}
l@{}
}
\toprule
Method
& \makebox[\linewidth][c]{\shortstack{Original PC\\inference objective}}
& \shortstack{Spatial\\locality}
& \shortstack{Temporal\\locality}
& Auxiliary mechanisms \\
\midrule
BP
& --- & --- & --- & --- \\
PC
& $\checkmark$ & $\checkmark$ & $\checkmark$
& --- \\
PC-ALM \citep{seely2026augmentedlagrangianpredictivecoding}
& $\times$ & $\checkmark$ & $\checkmark$
& --- \\
ePC \citep{goemaere2026epc}
& $\checkmark$ & $\times$ & $\checkmark$
& --- \\
Meta-PCN \citep{ha2026stable}
& $\times$ & $\checkmark$ & $\times$
& --- \\
Sequential inference \citep{alonso2024aaai-understanding}
& $\checkmark$ & $\checkmark$ & $\checkmark$
& Ordered layerwise updates \\
Initialization methods
\citep{pinchetti2026fasterpredictivecodingnetworks}
& $\checkmark$ & $\checkmark$ & $\checkmark$
& Initialization from inference history \\
$\mu$PC \citep{NEURIPS2025_7ea5ad70}
& $\checkmark$ & $\checkmark$ & $\checkmark$
& Width- and depth-dependent scaling \\
\textbf{Fenchel-PC (ours)}
& $\checkmark$ & $\checkmark$ & $\checkmark$
& --- \\
\bottomrule
\end{tabular*}
\end{table*}

\subsection{Classification Experiments}
\label{sec:classification_experiments}

We use standard PC as the primary baseline to evaluate
Fenchel-PC on supervised image-classification tasks.
Backpropagation (BP) serves as a reference for
classification performance.
The MLP and VGG settings follow the tasks and architectures
used in the PCX benchmark suite \citep{ICLR2025_581df42e}.

We evaluate four-layer MLPs on MNIST \citep{lecun1998gradient}
and Fashion-MNIST \citep{xiao2017fashion},
VGG-5 \citep{simonyan2015very} on CIFAR-10
\citep{krizhevsky2009learning}, and VGG-5, VGG-7,
and ResNet-18 on CIFAR-100.
Each combination is evaluated with mean squared error (MSE)
and cross-entropy (CE) as training losses.
We use the PC and BP hyperparameters released with PCX
for the MLP and VGG settings.
In all other cases, we tune hyperparameters separately
based on validation accuracy.
To match the inference iteration budget, Fenchel-PC uses
the same number of inference steps $T$ as PC in each setting.
Detailed experimental settings are provided in
Appendix~\ref{app:classification_setup}.

Table~\ref{tab:test_accuracy} summarizes the classification results.
On the shallow MLPs, Fenchel-PC, PC, and BP achieve similar
accuracies on MNIST and Fashion-MNIST.
Signals travel through fewer layers in these networks,
so the speed of inference convergence has less influence on learning.
On the deeper VGG and ResNet networks, Fenchel-PC consistently
outperforms PC under both loss functions.
This improvement stems from more accurate state and error
estimates obtained within the same number of inference steps
(Figures~\ref{fig:layerwise_convergence} and~\ref{fig:app_error_convergence}).
Fenchel-PC's accuracy advantage over PC
is more pronounced on deeper architectures.
These accuracy gains come with comparable per-step inference times.
Across the timing benchmarks, Fenchel-PC's runtime per inference
step ranges from approximately 8\% lower to 23\% higher than
that of PC (Appendix~\ref{app:computational_cost}).
Fenchel-PC can retain its accuracy advantage over PC at matched
training times (Appendix~\ref{app:learning_curves}).
Fenchel-PC remains below BP in some deep-network settings.
These gaps may reflect incomplete convergence caused by
local propagation delays.

\section{Related Work}
\label{sec:related_methods}

Several methods modify PC's inference dynamics to improve
learning in deep networks.
PC-ALM, ePC, and Meta-PCN are particularly relevant because
they reorganize neural-state and prediction-error computations
during inference.
Fenchel-PC differs from these methods in both its inference
dynamics and properties.

PC-ALM \citep{seely2026augmentedlagrangianpredictivecoding}
introduces layerwise Lagrange multipliers to drive neural
states toward their forward predictions.
It alternates between gradient descent on the neural states
and gradient ascent on the multipliers.
At equilibrium, its weight updates recover BP gradients
rather than those at PC equilibria.
ePC \citep{goemaere2026epc} treats prediction errors as the
independent variables during inference and updates them by
gradient descent.
However, updates to its error-neuron states require
differentiation through the network and are not spatially local.
Meta-PCN \citep{ha2026stable} minimizes errors in predicting
prediction errors, enabling direct, local backward error propagation.
Yet it changes PC's equilibrium conditions and relies
on predictions fixed at initialization, violating temporal locality.
By contrast, Fenchel-PC preserves PC's original inference
objective and both spatial and temporal locality.
Appendix~\ref{app:reported_accuracy_comparison} compares the
classification accuracies reported for Fenchel-PC, ePC, and Meta-PCN.

Some other methods retain PC's inference objective
and local inference updates.
Examples include sequential inference
\citep{alonso2024aaai-understanding},
initialization methods
\citep{pinchetti2026fasterpredictivecodingnetworks},
and $\mu$PC \citep{NEURIPS2025_7ea5ad70}.
These methods introduce auxiliary mechanisms that make
the algorithmic structure more complex.
By contrast, Fenchel-PC modifies only the local state-update rules,
which preserves PC's structural simplicity and makes
implementation straightforward.
\cref{tab:method_properties} compares the properties
and auxiliary mechanisms of all the methods discussed above.

\section{Conclusion}
\label{sec:conclusion}

Slow inference in PC does not stem solely from local connectivity.
Coupling forward and backward propagation through a shared
pathway also slows it down.
Fenchel-PC separates these pathways using dynamics based on
a Fenchel saddle-point formulation of the PC free energy.
It preserves PC's equilibrium neural states, spatial and
temporal locality, and structural simplicity, hence its
biological plausibility.
Spectral analysis of linear networks and inference experiments
show that this separation can accelerate inference while
retaining local interactions.
With the same number of inference steps as PC, Fenchel-PC
also achieves higher classification accuracy in deep networks.

Fenchel-PC requires its hidden error-neuron states
to be stored independently.
PC implementations, however, also commonly maintain separate
error-neuron states, particularly in biological models.
Fenchel-PC allows both neural and error-neuron states
to evolve dynamically, unifying their update structure.
Additionally, our spectral analysis and convergence experiments
reveal a trade-off between convergence speed and stability.
The variant in Appendix~\ref{app:broader_convergence} allows us to
tune this trade-off by adjusting the coupling between the two pathways.
Developing inference dynamics that retain Fenchel-PC's speed
advantage while converging reliably remains an important direction.

The simple structure and local interactions of Fenchel-PC
make it a promising candidate for implementation on
neuromorphic hardware to support learning in deep networks.
Future work could investigate whether faster convergence
translates into lower latency and energy consumption.
To address the hardware challenge of maintaining feedback weights
as exact transposes of forward weights, Fenchel-PC could be
combined with feedback alignment \citep{lillicrap2016random}
or learned feedback mechanisms \citep{NEURIPS2019_f387624d}.
Additionally, Fenchel-PC may complement methods that modify
other aspects of learning.
For instance, combining it with weight updates during inference, as in
iPC \citep{ICLR2024_554414e5}, or with additional feedback
connections may further improve learning efficiency and performance.

\section*{Impact Statement}

This paper presents work whose goal is to advance the field
of machine learning. There are many potential societal
consequences of our work, none of which we feel must be
specifically highlighted here.

\section*{AI Disclosure Statement}

The authors used generative AI tools to suggest wording,
improve clarity, proofread, and identify potentially
relevant literature.
These tools also assisted with mathematical derivations
by suggesting possible intermediate steps, as well as
with writing and debugging portions of the experimental
code. The authors reviewed the text, checked the cited
claims against the original sources, verified the
derivations, and tested the code. The authors take full
responsibility for the content of the paper.


\bibliography{ref,appendix}
\bibliographystyle{icml2027}

\newpage
\appendix
\onecolumn
\section{Implementation of PC and Fenchel-PC}
\label{app:implementation}

We provide the core code for one inference step of PC and
Fenchel-PC below.
The two snippets apply forward Euler to the dynamics in
\cref{eq:pc_continuous,eq:fenchel_local_dynamics}, respectively.
The code corresponds to the inference phases in
\cref{alg:pc,alg:fenchel_pc}.

\paragraph{PC.}
\begin{verbatim}
@torch.no_grad()
def step(self, x, y, z, mu_1=None):
    eta = self.state_lr
    z, mu = layer_predictions(self.layers, x, z, mu_1)
    epsilon_L = output_error(mu[-1], y, self.loss)
    epsilon = list(torch._foreach_sub(z, mu[:-1]))
    feedback = state_feedback(z, mu, epsilon[1:] + [epsilon_L])
    target = torch._foreach_add(mu[:-1], feedback)
    z_next = list(torch._foreach_lerp(z, target, eta))
    return z_next
\end{verbatim}

\paragraph{Fenchel-PC.}
\begin{verbatim}
@torch.no_grad()
def step(self, x, y, z, epsilon, mu_1=None):
    eta = self.state_lr
    z, mu = layer_predictions(self.layers, x, z, mu_1)
    epsilon_L = output_error(mu[-1], y, self.loss)
    feedback = state_feedback(z, mu, epsilon[1:] + [epsilon_L])
    target = torch._foreach_add(mu[:-1], epsilon, alpha=0.5)
    torch._foreach_add_(target, feedback, alpha=0.5)
    z_next = list(torch._foreach_lerp(z, target, eta))
    epsilon_next = list(torch._foreach_lerp(epsilon, feedback, eta))
    return z_next, epsilon_next
\end{verbatim}

PC first computes \texttt{epsilon} algebraically from the
current neural states and then updates \texttt{z},
following \cref{eq:pc_continuous}.
Fenchel-PC instead updates \texttt{epsilon} and \texttt{z}
simultaneously according to the dynamics in
\cref{eq:fenchel_local_dynamics}.
Both implementations share the computation of the forward
predictions $\mu_i$ (\texttt{mu}) and the backward
error-feedback term (\texttt{feedback}), so Fenchel-PC
requires no additional forward or feedback
matrix--vector products.
All other computations are shared.

\section{Spectral Convergence Analysis}
\label{app:spectral_analysis}

\subsection{Optimal Spectral Convergence Factor}
\label{app:spectral_setup}

This subsection explains how the spectral convergence factor is obtained from the inference dynamics matrix and how it characterizes asymptotic convergence speed.

Using PC as an example, we consider how a single inference
step changes the deviation
$\boldsymbol{v}=\boldsymbol{z}-\boldsymbol{z}^\star$
from equilibrium.
PC inference follows gradient descent on the quadratic
free energy in \cref{eq:pc_matrix_energy}, so
\[
\dot{\boldsymbol{z}}
=-\nabla_{\boldsymbol{z}}F
=-B^\top(B\boldsymbol{z}-b)-A^\top(A\boldsymbol{z}-y).
\]
Since $\nabla_{\boldsymbol{z}}F(\boldsymbol{z}^\star)=0$,
the difference between the gradients at $\boldsymbol{z}$
and $\boldsymbol{z}^\star$ is
$S(\boldsymbol{z}-\boldsymbol{z}^\star)$.
This gives the deviation dynamics in \cref{eq:pc_hessian_dynamics}
and, by forward Euler discretization, the corresponding update:
\begin{equation}
\dot{\boldsymbol{v}}=-S\boldsymbol{v},
\qquad
\boldsymbol{v}^{(k+1)}=(I-\eta S)\boldsymbol{v}^{(k)},
\label{eq:app_deviation_dynamics}
\end{equation}
where $S=B^\top B+A^\top A$ and $\eta>0$ is the step size.

At a fixed step size, let $v_\lambda^{(k)}$ denote the
component of $\boldsymbol{v}^{(k)}$ along a unit eigenvector
$u$ of $S$ with eigenvalue $\lambda$.
This component evolves as
\begin{equation}
v_\lambda^{(k)}=(1-\eta\lambda)^k v_\lambda^{(0)}.
\label{eq:app_modal_update}
\end{equation}
Its magnitude is therefore multiplied by
$|1-\eta\lambda|$ at each update.

The most slowly decaying component determines the spectral
convergence factor at a fixed step size \citep{saad2003iterative}:
\begin{equation}
q_{\mathrm{PC}}(\eta)
=\max_{\lambda\in\sigma(S)}|1-\eta\lambda|,
\label{eq:app_spectral_factor}
\end{equation}
where $\sigma(S)$ denotes the spectrum of $S$,
the set of its eigenvalues.
The asymptotic convergence rate of neural states is governed
by the most slowly decaying component.
At a fixed step size, this component satisfies
\begin{equation}
|v_{\mathrm{slow}}^{(k)}|
=|v_{\mathrm{slow}}^{(0)}|
\bigl(q_{\mathrm{PC}}(\eta)\bigr)^k,
\label{eq:app_pc_modal_decay}
\end{equation}
where $v_{\mathrm{slow}}^{(k)}$ denotes the most slowly
decaying component $v_\lambda^{(k)}$.
A factor below one indicates convergence, and smaller
factors imply faster asymptotic decay.

In practice, the step size $\eta$ is a tunable hyperparameter that can be chosen to accelerate inference. We therefore use the optimal spectral convergence factor, obtained at the optimal step size, to characterize asymptotic convergence speed:
\begin{equation}
q_{\mathrm{PC}}^\star
=\min_{\eta>0}q_{\mathrm{PC}}(\eta)
=\min_{\eta>0}\max_{\lambda\in\sigma(S)}
|1-\eta\lambda|.
\label{eq:app_optimal_spectral_factor}
\end{equation}

\paragraph{Shared random-network assumptions.}
To derive analytical expressions for the optimal
spectral convergence factors of PC and Fenchel-PC
in Appendices~\ref{app:pc_spectral}
and~\ref{app:fenchel_spectral},
we use the same random-network setting.
The networks have hidden width $n$ and fixed
output dimension $n_L=r$.
For $l=2,\ldots,L$, the weight entries are sampled
independently as
\begin{equation}
(W_l)_{ab}\sim\mathcal N(0,s/n)
\label{eq:app_weight_distribution}
\end{equation}
and remain fixed during inference.
Here, $s>0$ controls the scale of interlayer coupling
through $\mathbb E[W_lW_l^\top]=sI$.
Both derivations consider fixed $0<s<1$ and fixed $r$,
taking $n\to\infty$ at each fixed depth
before taking $L\to\infty$.

\subsection{Spectral Convergence of PC}
\label{app:pc_spectral}

The PC inference dynamics matrix in Equation~\eqref{eq:pc_hessian_dynamics} is $S=B^\top B+A^\top A$, where $B$ and $A$ are defined in Equation~\eqref{eq:pc_residual_matrices}. The block lower-triangular matrix $B$ encodes hidden-layer prediction residuals, while $A$ maps the hidden states to the output prediction. Since $B$ has identity diagonal blocks, it is invertible, making $S$ symmetric positive definite.
Its smallest and largest eigenvalues, denoted by
$\lambda_{\min}$ and $\lambda_{\max}$, therefore determine
the spectral convergence factor in Equation~\eqref{eq:app_spectral_factor}:
\begin{equation}
q_{\mathrm{PC}}(\eta)
=\max\bigl\{|1-\eta\lambda_{\min}|,
                 |1-\eta\lambda_{\max}|\bigr\}.
\label{eq:app_pc_endpoint_factor}
\end{equation}
The optimal spectral convergence factor is attained at the step size
$\eta_{\mathrm{PC}}^\star=2/(\lambda_{\min}+\lambda_{\max})$
and is given by
\begin{equation}
q_{\mathrm{PC}}^\star
=\frac{\lambda_{\max}-\lambda_{\min}}
       {\lambda_{\max}+\lambda_{\min}}.
\label{eq:app_pc_finite_optimum}
\end{equation}
We therefore seek the two extreme eigenvalues in the limit
of wide, deep networks.
We locate the extreme eigenvalues through the endpoints
of the limiting eigenvalue distribution, called spectral edges.
We first calculate these edges for a cyclic completion,
then transfer them to $S$ using interlacing and
Rayleigh-quotient bounds.

\paragraph{Spectral edges of a cyclic completion.}
Stacking the coefficients of the hidden and output
prediction residuals gives
\begin{equation}
D_r(L)=
\begin{pmatrix}
I & 0 & \cdots & 0\\
-W_2 & I & \ddots & \vdots\\
0 & \ddots & \ddots & 0\\
0 & \cdots & -W_{L-1} & I\\
0 & \cdots & 0 & -W_L
\end{pmatrix},
\qquad S=D_r(L)^\top D_r(L).
\label{eq:app_pc_residual_family}
\end{equation}
The subscript and argument record the output dimension
and network depth, respectively.
We first complete $D_r(L)$ to $D_n(L)$, which has output width $n$.
For $n\geq r$, this is done by adding independent Gaussian
rows to $W_L$:
\begin{equation}
W_{L,n}=
\begin{pmatrix}
W_L\\ W_L^{\mathrm{add}}
\end{pmatrix},
\qquad
(W_L^{\mathrm{add}})_{ab}\sim\mathcal N(0,s/n).
\label{eq:app_pc_output_completion}
\end{equation}
We then add one block column to obtain the cyclic matrix
\begin{equation}
C=
\begin{pmatrix}
I & 0 & \cdots & -U\\
-W_2 & I & \ddots & 0\\
0 & \ddots & \ddots & \vdots\\
0 & \cdots & -W_{L,n} & I
\end{pmatrix},
\label{eq:app_pc_square_completion}
\end{equation}
where $U$ is an independent $n\times n$ Gaussian matrix
with entry variance $s/n$.
The cycle gives every block row and column the same structure:
one identity block and one Gaussian block.
This symmetry reduces the spectral calculation to a scalar
Dyson equation.

To calculate the spectral edges of $C^\top C$, introduce
the symmetric matrix
\begin{equation}
H=
\begin{pmatrix}
0&C\\ C^\top&0
\end{pmatrix}.
\label{eq:app_pc_hermitization}
\end{equation}
Its eigenvalues are the positive and negative singular values
of $C$, so their squares determine the spectrum of $C^\top C$.
Let $m(\omega)$ denote the Stieltjes transform of the limiting
eigenvalue distribution of $H$.
At fixed $L$, it is obtained from the width limit
\begin{equation}
\frac{1}{2Ln}\operatorname{tr}(H-\omega I)^{-1}
\xrightarrow[n\to\infty]{\mathbb P}m(\omega),
\qquad \operatorname{Im}\omega>0.
\label{eq:app_pc_spectral_average}
\end{equation}
As $\omega$ approaches the real axis, the imaginary part
of $m(\omega)$ reveals the limiting eigenvalue density
near $\operatorname{Re}\omega$.
Applying the matrix Dyson equation in \citet{alt2019location}
to $H$ and using cyclic symmetry gives
\begin{equation}
m(\omega)
=-\frac{\omega+sm(\omega)}
        {(\omega+sm(\omega))^2-1}.
\label{eq:app_pc_dyson_equation}
\end{equation}

Setting $t=\omega+sm(\omega)$ gives
\begin{equation}
m=-\frac{t}{t^2-1},
\qquad
\omega=t+\frac{st}{t^2-1}.
\label{eq:app_pc_dyson_parametrization}
\end{equation}
We locate the spectral edges of $H$ at the turning points
of $\omega(t)$ for real $t$:
\begin{equation}
\frac{d\omega}{dt}
=1-\frac{s(t^2+1)}{(t^2-1)^2}=0.
\label{eq:app_pc_edge_condition}
\end{equation}
Solving gives
\begin{equation}
t_\pm=\sqrt{1+\frac{s}{2}\pm\frac12\sqrt{s^2+8s}}.
\label{eq:app_pc_edge_parameters}
\end{equation}
For $0<s<1$, the two positive solutions satisfy $0<t_-<1<t_+$.
Substituting them into $\omega(t)$ gives the endpoints of
the positive eigenvalue interval of $H$:
\begin{equation}
\omega_\pm=t_\pm+\frac{st_\pm}{t_\pm^2-1}.
\label{eq:app_pc_h_edges}
\end{equation}
Squaring these endpoints gives the spectral edges of
$C^\top C$, which we denote by $\ell_\pm(s)$:
\begin{equation}
\ell_\pm(s)=\omega_\pm^2
=\frac{8+20s-s^2\pm(s+8)\sqrt{s^2+8s}}{8},
\qquad 0<s<1.
\label{eq:app_pc_spectral_edges}
\end{equation}
The limiting eigenvalue distribution of $C^\top C$ has support
$[\ell_-(s),\ell_+(s)]$.
Every fixed interval immediately inside either edge
has positive mass.

\paragraph{From the cycle to output width $n$.}
We next transfer the spectral edges of $C^\top C$
to $D_n(L)^\top D_n(L)$.
The first $(L-1)n$ columns of $C$ form $D_n(L)$.
Consequently, $D_n(L)^\top D_n(L)$ is the leading principal
submatrix of $C^\top C$ of size $(L-1)n$.
Write the eigenvalues of $C^\top C$ as
$\alpha_1\leq\cdots\leq\alpha_{Ln}$ and those of
$D_n(L)^\top D_n(L)$ as
$\lambda_1\leq\cdots\leq\lambda_{(L-1)n}$.
Cauchy's interlacing theorem gives
\begin{equation}
\alpha_1\leq\lambda_1\leq\alpha_{n+1}.
\label{eq:app_pc_completion_interlacing_min}
\end{equation}
\begin{equation}
\alpha_{(L-1)n}
\leq\lambda_{(L-1)n}
\leq\alpha_{Ln}.
\label{eq:app_pc_completion_interlacing_max}
\end{equation}
At fixed $L$, the spectral inclusion theorem of
\citet[Theorem~5.10]{schultz2005noncommutative}, applied to $H$,
rules out isolated eigenvalues that remain outside the
limiting spectral support.
Together with the limiting eigenvalue distribution, it gives
\begin{equation}
\alpha_1\xrightarrow[n\to\infty]{\mathbb P}\ell_-(s),
\qquad
\alpha_{Ln}\xrightarrow[n\to\infty]{\mathbb P}\ell_+(s).
\label{eq:app_pc_completed_extremes}
\end{equation}
The eigenvalues $\alpha_{n+1}$ and $\alpha_{(L-1)n}$ have
asymptotic relative ranks $1/L$ and $1-1/L$, respectively.
As $L\to\infty$, these ranks approach the two ends of the
distribution.
Combining these relative ranks with the positive fraction
of eigenvalues in every fixed interval inside either endpoint gives
\begin{equation}
\alpha_{n+1}\xrightarrow[n\to\infty\text{, then }L\to\infty]{\mathbb P}\ell_-(s),
\qquad
\alpha_{(L-1)n}\xrightarrow[n\to\infty\text{, then }L\to\infty]{\mathbb P}\ell_+(s).
\label{eq:app_pc_inner_extremes}
\end{equation}
Combining these limits with the interlacing inequalities gives
\begin{equation}
\lambda_1\xrightarrow[n\to\infty\text{, then }L\to\infty]{\mathbb P}\ell_-(s),
\qquad
\lambda_{(L-1)n}\xrightarrow[n\to\infty\text{, then }L\to\infty]{\mathbb P}\ell_+(s).
\label{eq:app_pc_square_output_edges}
\end{equation}

\paragraph{Returning to fixed output dimension.}
We now transfer these edges to the original inference dynamics matrix $S$.
We do so by proving the following bounds:
\begin{equation}
\lambda_{\max}\!\left(D_n(L-1)^\top D_n(L-1)\right)
\leq\lambda_{\max}(S)
\leq\lambda_{\max}\!\left(D_n(L)^\top D_n(L)\right),
\label{eq:app_pc_upper_edge_bounds}
\end{equation}
and
\begin{equation}
\lambda_{\min}\!\left(\widehat D_n(2L-1)^\top\widehat D_n(2L-1)\right)-R_L
\leq\lambda_{\min}(S)
\leq\lambda_{\min}\!\left(D_n(L-1)^\top D_n(L-1)\right),
\label{eq:app_pc_lower_edge_bounds}
\end{equation}
where $\widehat D_n(2L-1)$ is the matrix for an extended
network constructed below, and $R_L\geq0$ is its
additional output residual energy.

\emph{The lower bound on $\lambda_{\max}$ and upper bound
on $\lambda_{\min}$.}
The matrix $D_n(L-1)^\top D_n(L-1)$ is the leading principal
submatrix of $S$ of size $(L-2)n$.
Cauchy's interlacing theorem therefore gives
\begin{equation}
\lambda_{\max}\!\left(D_n(L-1)^\top D_n(L-1)\right)
\leq\lambda_{\max}(S),
\qquad
\lambda_{\min}(S)
\leq\lambda_{\min}\!\left(D_n(L-1)^\top D_n(L-1)\right).
\label{eq:app_pc_principal_submatrix_bounds}
\end{equation}

\emph{The upper bound on $\lambda_{\max}$.}
For any $v=(v_1^\top,\ldots,v_{L-1}^\top)^\top$,
the added output rows give
\begin{equation}
v^\top D_n(L)^\top D_n(L)v
=v^\top Sv+\|W_L^{\mathrm{add}}v_{L-1}\|_2^2
\geq v^\top Sv.
\label{eq:app_pc_output_monotonicity}
\end{equation}
The Rayleigh--Ritz characterization then gives
\begin{equation}
\lambda_{\max}(S)
=\max_{v\ne0}\frac{v^\top Sv}{\|v\|_2^2}
\leq\max_{v\ne0}\frac{v^\top D_n(L)^\top D_n(L)v}{\|v\|_2^2}
=\lambda_{\max}\!\left(D_n(L)^\top D_n(L)\right).
\label{eq:app_pc_maximum_rayleigh}
\end{equation}

\emph{The lower bound on $\lambda_{\min}$.}
To obtain a lower bound on $\lambda_{\min}(S)$, we compare
it with the minimum Rayleigh quotient of an extended network.
Extend the network by $L-1$ hidden layers, using new independent
$n\times n$ Gaussian weights
$\widehat W_L,\ldots,\widehat W_{2L-1}$ with entry variance $s/n$.
Let $\widehat D_n(2L-1)$ be the corresponding matrix.
For a block vector $\widehat v$, write
$v=(\widehat v_1^\top,\ldots,\widehat v_{L-1}^\top)^\top$.
The Rayleigh--Ritz characterization gives
\begin{equation}
\lambda_{\min}\!\left(\widehat D_n(2L-1)^\top\widehat D_n(2L-1)\right)
=\min_{\widehat v\ne0}
\frac{\|Bv\|_2^2+\sum_{i=L}^{2L-2}\|\widehat v_i-\widehat W_i\widehat v_{i-1}\|_2^2+\|\widehat W_{2L-1}\widehat v_{2L-2}\|_2^2}
     {\sum_{i=1}^{2L-2}\|\widehat v_i\|_2^2}.
\label{eq:app_pc_extension_energy_expansion}
\end{equation}
To relate this quotient to $\lambda_{\min}(S)$, choose
$v$, the portion corresponding to the original hidden layers,
to be a unit eigenvector of $S$ associated with its smallest eigenvalue:
\begin{equation}
Sv=\lambda_{\min}(S)v,
\qquad \|v\|_2=1.
\label{eq:app_pc_minimum_eigenvector}
\end{equation}
Complete this choice of $\widehat v$ by propagating $v$
through the added hidden layers:
\begin{equation}
\widehat v_i=v_i\quad(1\leq i\leq L-1),
\qquad
\widehat v_i=\widehat W_i\widehat v_{i-1}
\quad(L\leq i\leq2L-2).
\label{eq:app_pc_extended_vector}
\end{equation}
With this choice, the added hidden-layer residuals vanish, leaving
\begin{equation}
\|\widehat D_n(2L-1)\widehat v\|_2^2
=\lambda_{\min}(S)-\|W_Lv_{L-1}\|_2^2
+\|\widehat W_{2L-1}\widehat v_{2L-2}\|_2^2.
\label{eq:app_pc_extension_energy}
\end{equation}
Denote the remaining output contribution by
\begin{equation}
R_L
=\|\widehat W_{2L-1}\widehat v_{2L-2}\|_2^2
=\|\widehat W_{2L-1}\cdots\widehat W_Lv_{L-1}\|_2^2.
\label{eq:app_pc_extension_output}
\end{equation}
The extended vector also satisfies
\begin{equation}
\|\widehat v\|_2^2
=\sum_{i=1}^{2L-2}\|\widehat v_i\|_2^2
\geq\sum_{i=1}^{L-1}\|v_i\|_2^2=1.
\label{eq:app_pc_extended_vector_norm}
\end{equation}
Evaluating the Rayleigh quotient at this vector therefore gives
\begin{equation}
\lambda_{\min}\!\left(\widehat D_n(2L-1)^\top\widehat D_n(2L-1)\right)
\leq\frac{\|\widehat D_n(2L-1)\widehat v\|_2^2}{\|\widehat v\|_2^2}
\leq\lambda_{\min}(S)+R_L,
\label{eq:app_pc_extension_rayleigh}
\end{equation}
which proves the remaining lower bound.
We next estimate $R_L$ to show that the added output
contribution vanishes as depth increases.
Each independent Gaussian weight matrix multiplies the expected
squared norm by $s$, so conditioning successively gives
\begin{equation}
\mathbb E[R_L\mid v]
=s\,\mathbb E[\|\widehat W_{2L-2}\cdots\widehat W_Lv_{L-1}\|_2^2\mid v]
=\cdots=s^{L-1}\mathbb E[\|\widehat W_Lv_{L-1}\|_2^2\mid v]
=s^L\|v_{L-1}\|_2^2
\leq s^L.
\label{eq:app_pc_extension_remainder}
\end{equation}
Since $0<s<1$, this yields
\begin{equation}
R_L\xrightarrow[L\to\infty]{\mathbb P}0.
\label{eq:app_pc_extension_remainder_limit}
\end{equation}

All four bounds are now established.
Applying Equation~\eqref{eq:app_pc_square_output_edges}
to networks of depths $L-1$, $L$, and $2L-1$ gives
\begin{equation}
\left(
\lambda_{\max}\!\left(D_n(L-1)^\top D_n(L-1)\right),
\lambda_{\max}\!\left(D_n(L)^\top D_n(L)\right)
\right)
\xrightarrow[n\to\infty\text{, then }L\to\infty]{\mathbb P}
\bigl(\ell_+(s),\ell_+(s)\bigr).
\label{eq:app_pc_upper_bounds_limits}
\end{equation}
\begin{equation}
\left(
\lambda_{\min}\!\left(\widehat D_n(2L-1)^\top\widehat D_n(2L-1)\right),
\lambda_{\min}\!\left(D_n(L-1)^\top D_n(L-1)\right)
\right)
\xrightarrow[n\to\infty\text{, then }L\to\infty]{\mathbb P}
\bigl(\ell_-(s),\ell_-(s)\bigr).
\label{eq:app_pc_lower_bounds_limits}
\end{equation}
Together with $R_L$ tending to zero, the bounds give
\begin{equation}
\lambda_{\min}(S)\xrightarrow[n\to\infty\text{, then }L\to\infty]{\mathbb P}\ell_-(s),
\qquad
\lambda_{\max}(S)\xrightarrow[n\to\infty\text{, then }L\to\infty]{\mathbb P}\ell_+(s).
\label{eq:app_pc_fixed_output_edges}
\end{equation}

Substitution into Equation~\eqref{eq:app_pc_finite_optimum}
gives
\begin{equation}
q_{\mathrm{PC}}^\star
\xrightarrow[n\to\infty\text{, then }L\to\infty]{\mathbb P}
q_{\mathrm{PC}}^{\star,\infty}(s)
=\frac{\ell_+(s)-\ell_-(s)}
       {\ell_+(s)+\ell_-(s)}
=\frac{(s+8)\sqrt{s^2+8s}}{8+20s-s^2},
\qquad 0<s<1.
\label{eq:app_pc_asymptotic_optimum}
\end{equation}

\subsection{Spectral Convergence of Fenchel-PC}
\label{app:fenchel_spectral}

We now derive the optimal spectral convergence factor of Fenchel-PC under the same random-network assumptions as in Appendix~\ref{app:pc_spectral}. The inference dynamics matrix in Equation~\eqref{eq:fenchel_dynamics_matrix} is
\begin{equation}
M=
\begin{pmatrix}
B+\frac12A^\top A & \frac12B^\top-I\\[2pt]
A^\top A & B^\top
\end{pmatrix},
\end{equation}
and its optimal spectral convergence factor is
\begin{equation}
q_{\mathrm{FPC}}^\star=\min_{\eta>0}\max_{\mu\in\sigma(M)}|1-\eta\mu|.
\label{eq:app_fpc_optimal_spectral_factor}
\end{equation}
Unlike the symmetric PC inference dynamics matrix $S$, $M$ can have complex eigenvalues, so the two-endpoint formula used for PC does not directly apply. We therefore analyze its characteristic equation to locate the eigenvalues and determine the optimal step size.

\paragraph{The eigenvalue equation.}
We derive an $r$-dimensional equation whose solutions determine the eigenvalues of $M$ other than $1$. The characteristic equation of $M$ is
\begin{equation}
\det(M-\mu I)=\det\!\left[(B^\top-\mu I)(B-\mu I)+\left(1-\frac{\mu}{2}\right)A^\top A\right]=0.
\label{eq:app_fpc_characteristic_equation}
\end{equation}
All diagonal blocks of $B$ are $I$, so $B-\mu I$ and $B^\top-\mu I$ are invertible whenever $\mu\ne1$. For these values, the characteristic equation becomes
\begin{equation}
(1-\mu)^{2(L-1)n}\det\!\left[I_r+\left(1-\frac{\mu}{2}\right)A(B-\mu I)^{-1}(B^\top-\mu I)^{-1}A^\top\right]=0.
\label{eq:app_fpc_factored_characteristic}
\end{equation}
Thus, the eigenvalues with $\mu\ne1$ satisfy
\begin{equation}
\det\!\left[I_r+\left(1-\frac{\mu}{2}\right)A(B-\mu I)^{-1}(B^\top-\mu I)^{-1}A^\top\right]=0.
\label{eq:app_fpc_output_determinant}
\end{equation}
As $n$ increases with $r$ fixed, most eigenvalues of $M$ take the trivial value $\mu=1$. The remaining eigenvalues, at most $2r(L-1)$ in number, are determined by this equation.

Write $\xi=\mu-1$.
Solving along the block rows of the lower triangular
matrix $B-\mu I$ yields
\begin{equation}
A(B-\mu I)^{-1}
=
\left(
\frac{(-1)^{L-1}P_{L-1}}{\xi^{L-1}},
\ldots,
\frac{P_2}{\xi^2},
-\frac{P_1}{\xi}
\right),
\label{eq:app_fpc_inverse_blocks}
\end{equation}
where
\begin{equation}
P_j=W_LW_{L-1}\cdots W_{L-j+1},
\qquad j=1,\ldots,L-1,
\label{eq:app_fpc_output_products}
\end{equation}
is the product of the $j$ consecutive weight matrices
ending at the output.
Consequently, the eigenvalues with $\mu\ne1$ satisfy
\begin{equation}
\det\!\left[
I_r+\frac{1-\xi}{2}
\sum_{j=1}^{L-1}\frac{P_jP_j^\top}{\xi^{2j}}
\right]=0.
\label{eq:app_fpc_reduced_determinant}
\end{equation}

\paragraph{Obtaining a scalar equation in the width limit.}
We next remove the random matrix products from
the reduced equation.
For the independent Gaussian weights,
the law of large numbers gives
\begin{equation}
P_jP_j^\top
\xrightarrow[n\to\infty]{\mathbb P}s^jI_r,
\qquad j=1,\ldots,L-1.
\label{eq:app_fpc_product_limit}
\end{equation}
Therefore, in the width limit,
Equation~\eqref{eq:app_fpc_reduced_determinant}
reduces to
\begin{equation}
1+\frac{1-\xi}{2}
\sum_{j=1}^{L-1}\frac{s^j}{\xi^{2j}}=0.
\label{eq:app_fpc_scalar_rational}
\end{equation}
Multiplying by $\xi^{2(L-1)}$ gives the polynomial
equation
\begin{equation}
\xi^{2(L-1)}
+\frac{1-\xi}{2}
\sum_{j=1}^{L-1}s^j\xi^{2(L-1-j)}=0.
\label{eq:app_fpc_scalar_polynomial}
\end{equation}

\paragraph{Locating the roots as depth increases.}
We now examine the locations of these roots as
$L\to\infty$.
We first prove that all roots satisfy
$|\xi|\leq\sqrt{s}$.
Summing the geometric series in
Equation~\eqref{eq:app_fpc_scalar_polynomial} gives
\begin{equation}
\left(\frac{\xi^2}{s}\right)^{L-1}
(2\xi^2-s\xi-s)=s(1-\xi).
\label{eq:app_fpc_root_equation}
\end{equation}
For $|\xi|>\sqrt{s}$ and $0<s<1$,
\begin{equation}
|2\xi^2-s\xi-s|^2-s^2|1-\xi|^2
=
4(|\xi|^2-s)(|\xi|^2-s\operatorname{Re}\xi)
+8s(\operatorname{Im}\xi)^2>0.
\label{eq:app_fpc_modulus_bound}
\end{equation}
Consequently,
\begin{equation}
\left|
\frac{s(1-\xi)}{2\xi^2-s\xi-s}
\right|
<1<
\left|\frac{\xi^2}{s}\right|^{L-1},
\end{equation}
contradicting
Equation~\eqref{eq:app_fpc_root_equation}.
Thus every root satisfies $|\xi|\leq\sqrt{s}$,
and the width-limit spectrum lies in
\begin{equation}
|\mu-1|\leq\sqrt{s}.
\label{eq:app_fpc_spectral_disk}
\end{equation}

\paragraph{Roots approaching the two real endpoints.}
We next show that roots approach both
$\sqrt{s}$ and $-\sqrt{s}$ as $L\to\infty$.
Together with the preceding bound, this identifies
two limiting eigenvalues that will determine the
optimal spectral convergence factor.

To find roots near these points, introduce a complex
parameter $t$ and write
\begin{equation}
\xi=\pm\sqrt{s}\,e^{t/(L-1)}.
\label{eq:app_fpc_endpoint_parameter}
\end{equation}
For bounded $t$, these expressions approach
$\pm\sqrt{s}$.
Substitution into
Equation~\eqref{eq:app_fpc_root_equation} gives
\begin{equation}
e^{2t}
\left(2e^{2t/(L-1)}
\mp\sqrt{s}\,e^{t/(L-1)}-1\right)
=
1\mp\sqrt{s}\,e^{t/(L-1)}.
\label{eq:app_fpc_endpoint_equation}
\end{equation}
As $L\to\infty$, this equation becomes
\begin{equation}
(1\mp\sqrt{s})(e^{2t}-1)=0.
\label{eq:app_fpc_endpoint_limit}
\end{equation}
The solution $t=\pi\mathrm{i}$ is a simple root,
since the derivative of the left-hand side there
is $2(1\mp\sqrt{s})\ne0$.
By the implicit function theorem,
Equation~\eqref{eq:app_fpc_endpoint_equation}
therefore has solutions
$t=\pi\mathrm{i}+O(L^{-1})$ for sufficiently large $L$.
The corresponding values of $\xi$ differ from
the additional roots $\pm\sqrt{s}$ introduced by
the geometric-series transformation, so they satisfy
Equation~\eqref{eq:app_fpc_scalar_polynomial}.
Hence there are roots and corresponding eigenvalues
satisfying
\begin{equation}
\xi_{L,\pm}
=
\pm\sqrt{s}\,
\exp\!\left(\frac{\pi\mathrm{i}}{L-1}+O(L^{-2})\right)
\xrightarrow[L\to\infty]{}\pm\sqrt{s},
\qquad
\mu_{L,\pm}=1+\xi_{L,\pm}
\xrightarrow[L\to\infty]{}1\pm\sqrt{s}.
\label{eq:app_fpc_endpoint_eigenvalues}
\end{equation}

\paragraph{The optimal spectral convergence factor.}
We now optimize the step size for the width-limit
spectrum, retaining the notation $\sigma(M)$ and
$q_{\mathrm{FPC}}^\star$ for the limiting spectrum
and its optimal spectral convergence factor.
Choosing $\eta=1$ gives
\begin{equation}
q_{\mathrm{FPC}}^\star
\leq
\max_{\mu\in\sigma(M)}|1-\mu|
\leq\sqrt{s}.
\label{eq:app_fpc_upper_bound}
\end{equation}
For the lower bound,
$|1-\eta\mu|\geq|1-\eta\operatorname{Re}\mu|$
gives
\begin{equation}
q_{\mathrm{FPC}}^\star
\geq
\min_{\eta>0}\max_{\mu\in\sigma(M)}
|1-\eta\operatorname{Re}\mu|.
\label{eq:app_fpc_real_part_bound}
\end{equation}
Using $\mu_{L,-}$ and $\mu_{L,+}$ in this bound,
we obtain
\begin{equation}
q_{\mathrm{FPC}}^\star
\geq
\frac{\operatorname{Re}\mu_{L,+}
      -\operatorname{Re}\mu_{L,-}}
     {\operatorname{Re}\mu_{L,+}
      +\operatorname{Re}\mu_{L,-}}
\xrightarrow[L\to\infty]{}\sqrt{s}.
\label{eq:app_fpc_lower_bound}
\end{equation}
The upper and lower bounds therefore coincide
in the depth limit, with $\eta=1$ attaining the
optimal spectral convergence factor:
\begin{equation}
q_{\mathrm{FPC}}^\star
\xrightarrow[n\to\infty\text{, then }L\to\infty]{\mathbb P}
q_{\mathrm{FPC}}^{\star,\infty}(s)=\sqrt{s},
\qquad
\eta_{\mathrm{FPC}}^{\star,\infty}=1,
\qquad 0<s<1.
\label{eq:app_fpc_optimal_factor}
\end{equation}

Together with Appendix~\ref{app:pc_spectral}, this analysis establishes the optimal spectral convergence factors of PC and Fenchel-PC in the width--depth limit under the same random-network assumptions and order of width and depth limits. They satisfy
\begin{equation}
q_{\mathrm{FPC}}^{\star,\infty}(s)=\sqrt{s}<\frac{(s+8)\sqrt{s^2+8s}}{8+20s-s^2}=q_{\mathrm{PC}}^{\star,\infty}(s),\qquad 0<s<1.
\label{eq:app_pc_fpc_factor_comparison}
\end{equation}
Thus, Fenchel-PC achieves faster asymptotic inference convergence in this setting. This provides a theoretical explanation for the acceleration obtained by separating forward state propagation through $B$ from backward error propagation through $B^\top$.

\subsection{Convergence Conditions and Scope of the Analysis}
\label{app:spectral_scope}

We now examine the convergence of PC and Fenchel-PC
when $s\geq1$, retaining the random-network setting
and the order of limits used above. Here, $s$ controls the weight scale through $(W_l)_{ab}\sim\mathcal N(0,s/n)$.

For a fixed linear network, the forward Euler iteration
converges to equilibrium from every initial deviation if and only if
every dynamics-matrix eigenvalue $\mu$ satisfies
$|1-\eta\mu|<1$.
Since
\begin{equation}
|1-\eta\mu|^2
=1-2\eta\operatorname{Re}\mu+\eta^2|\mu|^2,
\label{eq:app_euler_modal_stability}
\end{equation}
a positive convergent step size exists if and only if
all eigenvalues have positive real parts.

\paragraph{PC for $s\geq1$.}
We first apply this criterion to PC.
The PC inference dynamics matrix $S=B^\top B+A^\top A$ is positive
definite, so every fixed network admits convergent
step sizes
\begin{equation}
0<\eta<\frac{2}{\lambda_{\max}(S)}.
\label{eq:app_pc_stable_step_size}
\end{equation}
This remains true when $s\geq1$.

\paragraph{Fenchel-PC for $s=1$.}
We first establish convergence at $s=1$ and then determine the optimal spectral convergence factor in the width--depth limit. The disk bound in Equation~\eqref{eq:app_fpc_spectral_disk} extends to $s=1$, giving $|\xi|\leq1$, and $\xi=-1$ is not a root of Equation~\eqref{eq:app_fpc_scalar_polynomial}. Thus all eigenvalues $\mu=1+\xi$ have positive real parts, and a positive convergent step size exists.

As $L\to\infty$, $\mu_{L,-}\to0$ and $\mu_{L,+}\to2$,
giving the following bounds on the width-limit
optimal factor:
\begin{equation}
\frac{\operatorname{Re}\mu_{L,+}
      -\operatorname{Re}\mu_{L,-}}
     {\operatorname{Re}\mu_{L,+}
      +\operatorname{Re}\mu_{L,-}}
\leq q_{\mathrm{FPC}}^\star<1.
\label{eq:app_fpc_critical_bounds}
\end{equation}
Consequently,
\begin{equation}
q_{\mathrm{FPC}}^\star
\xrightarrow[n\to\infty\text{, then }L\to\infty]{\mathbb P}
q_{\mathrm{FPC}}^{\star,\infty}(1)=1.
\label{eq:app_fpc_critical_factor}
\end{equation}
Thus the width-limit dynamics converge at every
finite depth, while their optimal spectral
convergence factor approaches $1$ as depth increases.

\paragraph{Fenchel-PC for $s>1$.}
We next show why reducing the step size cannot
restore convergence for sufficiently deep Fenchel-PC
networks in the width limit.
The scalar eigenvalue equation
\eqref{eq:app_fpc_scalar_polynomial}
remains valid for any fixed $s>0$.
The construction of roots approaching $-\sqrt{s}$
also remains valid, giving eigenvalues in the
width-limit spectrum that satisfy
\begin{equation}
\mu_{L,-}\xrightarrow[L\to\infty]{}1-\sqrt{s}<0,
\qquad s>1.
\label{eq:app_fpc_unstable_endpoint}
\end{equation}
For sufficiently large $L$,
$\operatorname{Re}\mu_{L,-}<0$, and hence
\begin{equation}
|1-\eta\mu_{L,-}|^2
=1-2\eta\operatorname{Re}\mu_{L,-}
+\eta^2|\mu_{L,-}|^2>1,
\qquad \eta>0.
\label{eq:app_fpc_no_stable_step}
\end{equation}
Thus no positive step size yields convergence.
The probability of this instability tends to one
as $n\to\infty$.

Every positive step size gives a spectral convergence
factor greater than $1$, which approaches $1$
as the step size decreases to zero.
When computing the optimal factor in this regime,
we therefore use the zero step size and report
\begin{equation}
q_{\mathrm{FPC}}^\star=1,
\qquad
\eta_{\mathrm{FPC}}^\star=0.
\label{eq:app_fpc_nonconvergent_convention}
\end{equation}

\section{Design and Extension of the Inference Dynamics}
\label{app:dynamics_design}

\subsection{Choice of Coefficients}
\label{app:coupling_coefficients}

This subsection explains the coefficient choices in the Fenchel-PC inference dynamics of Equation~\eqref{eq:fenchel_dynamics}. Starting from the Fenchel representation $G$ derived in Section~\ref{sec:fenchel_representation}, we consider the following dynamics for solving the corresponding saddle-point inference problem:
\begin{equation}
\dot{\boldsymbol{z}}=-\alpha\nabla_{\boldsymbol{z}}G-\gamma\nabla_{\boldsymbol\epsilon}G,\qquad \dot{\boldsymbol\epsilon}=-\kappa\nabla_{\boldsymbol{z}}G+\rho\nabla_{\boldsymbol\epsilon}G.
\label{eq:app_general_inference_dynamics}
\end{equation}
Scalar coefficients preserve the spatial locality of these dynamics. We explain below the choice $\alpha=1/2$, $\gamma=\kappa=1$, and $\rho=0$.

\paragraph{The characteristic equation and the role of $\rho$.}
We initially leave all four coefficients unspecified. For the linear network considered in Appendix~\ref{app:spectral_setup}, the generalized Fenchel-PC inference dynamics matrix is
\begin{equation}
M_{\alpha,\gamma,\kappa,\rho}=\begin{pmatrix}\gamma B+\alpha A^\top A&\alpha B^\top-\gamma I\\ \kappa A^\top A-\rho B&\kappa B^\top+\rho I\end{pmatrix}.
\label{eq:app_general_dynamics_matrix}
\end{equation}
We use the optimal spectral convergence factor
\begin{equation}
q^\star=\min_{\eta>0}\max_{\mu\in\sigma(M_{\alpha,\gamma,\kappa,\rho})}|1-\eta\mu|
\label{eq:app_general_optimal_factor}
\end{equation}
to guide coefficient selection. This requires determining the eigenvalues $\mu$, which satisfy
\begin{equation}
\det\!\left[(\kappa B^\top-\mu I)(\gamma B-\mu I)+(\gamma\kappa-\alpha\mu)A^\top A+\rho\bigl(\alpha(B^\top B+A^\top A)-\mu I\bigr)\right]=0.
\label{eq:app_general_characteristic_equation}
\end{equation}

At $\rho=0$, the forward and backward pathways enter through the separate factors $\gamma B-\mu I$ and $\kappa B^\top-\mu I$. A nonzero $\rho$ adds the coupling term $\alpha\rho(B^\top B+A^\top A)$ and the damping term $-\rho\mu I$. We first choose $\rho=0$, corresponding to the separation of forward state propagation and backward error propagation described in Section~\ref{sec:fenchel_representation}. Appendix~\ref{app:broader_convergence} examines the extension with $\rho>0$.

\paragraph{Selecting $\gamma$ and $\kappa$.}
We reduce the characteristic equation at $\rho=0$ to determine $\gamma$ and $\kappa$. Since all diagonal blocks of $B$ are $I$,
\begin{equation}
\det(\gamma B-\mu I)=(\gamma-\mu)^{(L-1)n},\qquad \det(\kappa B^\top-\mu I)=(\kappa-\mu)^{(L-1)n}.
\label{eq:app_general_triangular_determinants}
\end{equation}
For $\mu\ne\gamma,\kappa$, the characteristic equation becomes
\begin{equation}
[(\gamma-\mu)(\kappa-\mu)]^{(L-1)n}\det\!\left[I_r+(\gamma\kappa-\alpha\mu)A(\gamma B-\mu I)^{-1}(\kappa B^\top-\mu I)^{-1}A^\top\right]=0.
\label{eq:app_general_factored_characteristic}
\end{equation}
Following the inverse-block expansion in Appendix~\ref{app:fenchel_spectral}, with $P_j=W_LW_{L-1}\cdots W_{L-j+1}$, we obtain the reduced characteristic equation
\begin{equation}
\det\!\left[I_r+(\gamma\kappa-\alpha\mu)\sum_{j=1}^{L-1}\frac{(\gamma\kappa)^{j-1}P_jP_j^\top}{[(\gamma-\mu)(\kappa-\mu)]^j}\right]=0.
\label{eq:app_general_reduced_characteristic}
\end{equation}
As $n$ increases with $r$ fixed, most eigenvalues take the trivial values $\mu=\gamma$ or $\mu=\kappa$. The remaining eigenvalues are determined by this reduced equation. Convergence with a positive step size therefore requires $\gamma,\kappa>0$.

In the width limit, applying the law of large numbers yields
\begin{equation}
1+\left(1-\frac{\alpha\mu}{\gamma\kappa}\right)\sum_{j=1}^{L-1}\left[\frac{\gamma\kappa s}{(\gamma-\mu)(\kappa-\mu)}\right]^j=0.
\label{eq:app_general_width_limit}
\end{equation}
For $0<s<1$, the endpoint argument in Appendix~\ref{app:fenchel_spectral} gives roots approaching
\begin{equation}
\mu_\pm=\frac{\gamma+\kappa\pm\sqrt{(\gamma-\kappa)^2+4\gamma\kappa s}}{2}
\label{eq:app_general_endpoints}
\end{equation}
as $L\to\infty$. The trivial eigenvalues lie between these endpoints:
\begin{equation}
0<\mu_-<\min\{\gamma,\kappa\}\leq\max\{\gamma,\kappa\}<\mu_+.
\label{eq:app_general_endpoint_order}
\end{equation}
Consequently, in the width--depth limit,
\begin{equation}
\liminf_{L\to\infty}\left(\lim_{n\to\infty}q^\star\right)\geq\frac{\mu_+-\mu_-}{\mu_++\mu_-}=\sqrt{s+(1-s)\left(\frac{\gamma-\kappa}{\gamma+\kappa}\right)^2}.
\label{eq:app_general_factor_lower_bound}
\end{equation}
This lower bound is minimized when $\gamma=\kappa$. Since changing the step size is equivalent to scaling all coefficients by the same factor, we use the normalized values $\gamma=\kappa=1$. As shown below, for $0<s<1$ and $0\leq\alpha\leq1/2$, these values attain the lower bound $\sqrt{s}$ in the width--depth limit. Thus, $\gamma=\kappa=1$ minimizes the optimal spectral convergence factor.

\paragraph{Selecting $\alpha$.}
With $\gamma=\kappa=1$, $\rho=0$, and $\xi=\mu-1$, the reduced equation becomes
\begin{equation}
1+(1-\alpha-\alpha\xi)\sum_{j=1}^{L-1}\frac{s^j}{\xi^{2j}}=0.
\label{eq:app_alpha_scalar_equation}
\end{equation}
To attain the factor $\sqrt{s}$ at $\eta=1$, we require all roots to satisfy $|\xi|\leq\sqrt{s}$. We show that
\begin{equation}
0\leq\alpha\leq\frac{1}{1+\sqrt{s}}
\label{eq:app_alpha_sufficient_range}
\end{equation}
is sufficient for this condition.

Summing the geometric series in the reduced equation gives
\begin{equation}
\left(\frac{\xi^2}{s}\right)^{L-1}(\xi^2-\alpha s\xi-\alpha s)=s(1-\alpha-\alpha\xi).
\label{eq:app_alpha_root_equation}
\end{equation}
For $\alpha$ in the stated interval, suppose that a root satisfies $|\xi|>\sqrt{s}$. We use the identity
\begin{equation}
|\xi^2-\alpha s\xi-\alpha s|^2-s^2|1-\alpha-\alpha\xi|^2=(|\xi|^2-s)\left[|\xi|^2+(1-2\alpha)s-2\alpha s\operatorname{Re}\xi\right]+4\alpha s(\operatorname{Im}\xi)^2.
\label{eq:app_alpha_modulus_identity}
\end{equation}
Since $\operatorname{Re}\xi\leq|\xi|$,
\begin{equation}
|\xi|^2+(1-2\alpha)s-2\alpha s\operatorname{Re}\xi\geq|\xi|^2-2\alpha s|\xi|+(1-2\alpha)s=(|\xi|-\sqrt{s})(|\xi|+\sqrt{s}-2\alpha s)+2s[1-\alpha(1+\sqrt{s})]>0.
\label{eq:app_alpha_positive_bracket}
\end{equation}
Therefore,
\begin{equation}
\left|\left(\frac{\xi^2}{s}\right)^{L-1}(\xi^2-\alpha s\xi-\alpha s)\right|>|\xi^2-\alpha s\xi-\alpha s|>s|1-\alpha-\alpha\xi|,
\label{eq:app_alpha_root_contradiction}
\end{equation}
contradicting the root equation.

\begin{figure}[t]
\centering
\includegraphics[width=\linewidth]{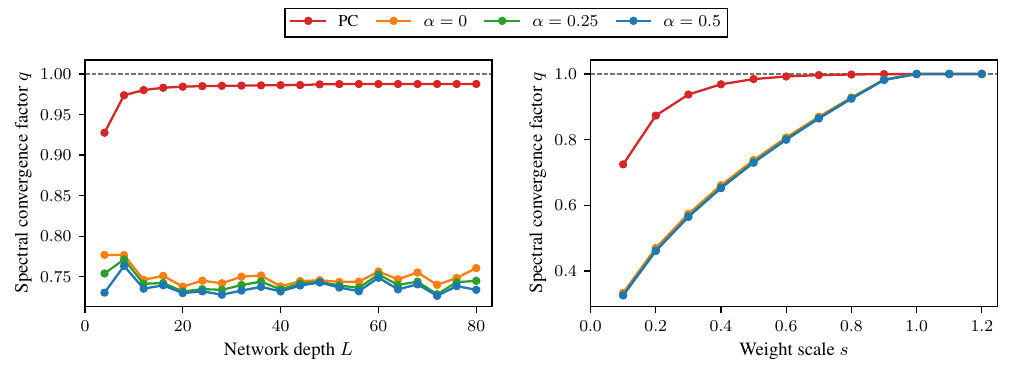}
\caption{Optimal spectral convergence factors of PC and Fenchel-PC with different values of $\alpha$. Left: dependence on network depth $L$ at $s=0.5$. Right: dependence on weight scale $s$ at $L=20$. Each numerical point is computed from a single network realization. For the tested settings with $s\geq1$, $q=1$ indicates that no positive Euler step size yields convergence for Fenchel-PC.}
\label{fig:app_alpha_spectral}
\end{figure}

The interval $0\leq\alpha\leq1/2$ satisfies this sufficient condition for every $0<s<1$. Together with the endpoint argument in Appendix~\ref{app:fenchel_spectral}, this yields the optimal spectral convergence factor $q^\star=\sqrt{s}$ in the width--depth limit. We choose $\alpha=1/2$, supported by numerical results at finite width and depth. Figure~\ref{fig:app_alpha_spectral} presents numerical results for the optimal spectral convergence factors for $\alpha\in\{0,0.25,0.5\}$. We use Gaussian random linear networks with hidden width $n=128$ and output dimension $r=10$, fixing $\gamma=\kappa=1$ and $\rho=0$. At each setting, all methods use the same randomly sampled network. All three choices exhibit similar convergence factors as network depth and weight scale vary. Nevertheless, $\alpha=1/2$ generally yields slightly smaller factors than the other two choices, supporting this selection.

Together, these considerations give the Fenchel-PC coefficients $\alpha=1/2$, $\gamma=\kappa=1$, and $\rho=0$. This combination separates forward state propagation from backward error propagation and minimizes the optimal spectral convergence factor among the coefficient choices considered with $\rho=0$. It therefore achieves the fastest asymptotic inference convergence in this family for the specified Gaussian random linear networks in the width--depth limit.

\subsection{A Variant with a Broader Convergence Region}
\label{app:broader_convergence}

This subsection introduces a variant of Fenchel-PC that broadens its convergence region. The variant modifies the dynamics of neural states and error-neuron states by introducing additional local connections that partially restore coupling between forward state propagation and backward error propagation. Keeping $\alpha=1/2$ and $\gamma=\kappa=1$, we consider
\begin{equation}
\dot{\boldsymbol{z}}=-\frac12\nabla_{\boldsymbol{z}}G-\nabla_{\boldsymbol\epsilon}G,\qquad \dot{\boldsymbol\epsilon}=-\nabla_{\boldsymbol{z}}G+\rho\nabla_{\boldsymbol\epsilon}G,\qquad \rho\geq0.
\label{eq:app_rho_dynamics}
\end{equation}
For hidden layers $i=1,\ldots,L-1$, these dynamics expand to
\begin{equation}
\dot z_i=-(z_i-\mu_i)+\frac12\epsilon_i+\frac12W_{i+1}^{\top}\!\left[\epsilon_{i+1}\odot f_{i+1}'(W_{i+1}z_i)\right],
\label{eq:app_rho_local_state_dynamics}
\end{equation}
\begin{equation}
\dot\epsilon_i=-\epsilon_i+W_{i+1}^{\top}\!\left[\epsilon_{i+1}\odot f_{i+1}'(W_{i+1}z_i)\right]+\rho(z_i-\mu_i-\epsilon_i).
\label{eq:app_rho_local_error_dynamics}
\end{equation}
The added term $\rho\nabla_{\epsilon_i}G=\rho(z_i-\mu_i-\epsilon_i)$ feeds the neural state and forward prediction into the error-neuron update. It uses quantities already available within layer $i$, preserving spatial locality and requiring only additional elementwise operations, with no additional matrix--vector products. Setting $\rho=0$ recovers the original Fenchel-PC dynamics. Positive $\rho$ can broaden the convergence region without changing PC's equilibrium neural states, but may reduce the convergence-speed advantage of Fenchel-PC.

\paragraph{Extending the convergence region.}
We next show that a sufficiently large $\rho$ allows inference to converge in any fixed linear network. To analyze the spectral convergence factor, we consider the characteristic equation with $\rho$:
\begin{equation}
\det\!\left[\mu^2I-\mu\left(B+B^\top+\frac12A^\top A+\rho I\right)+\left(1+\frac{\rho}{2}\right)(B^\top B+A^\top A)\right]=0.
\label{eq:app_rho_characteristic_equation}
\end{equation}
Since $B^\top B+A^\top A\succ0$, all eigenvalues $\mu$ have positive real parts if
\begin{equation}
B+B^\top+\frac12A^\top A+\rho I\succ0.
\label{eq:app_rho_positive_damping}
\end{equation}
This follows from the positive definiteness of the coefficient of $-\mu$ and the constant term in the quadratic eigenvalue equation. Thus, a sufficient condition for inference convergence is
\begin{equation}
\rho>-\lambda_{\min}\!\left(B+B^\top+\frac12A^\top A\right),\qquad \rho\geq0.
\label{eq:app_rho_sufficient_condition}
\end{equation}
Increasing $\rho$ sufficiently therefore enables inference to converge in the given linear network. The condition is sufficient rather than necessary, so inference may also converge at smaller values of $\rho$.

\begin{figure}[t]
\centering
\includegraphics[width=\linewidth]{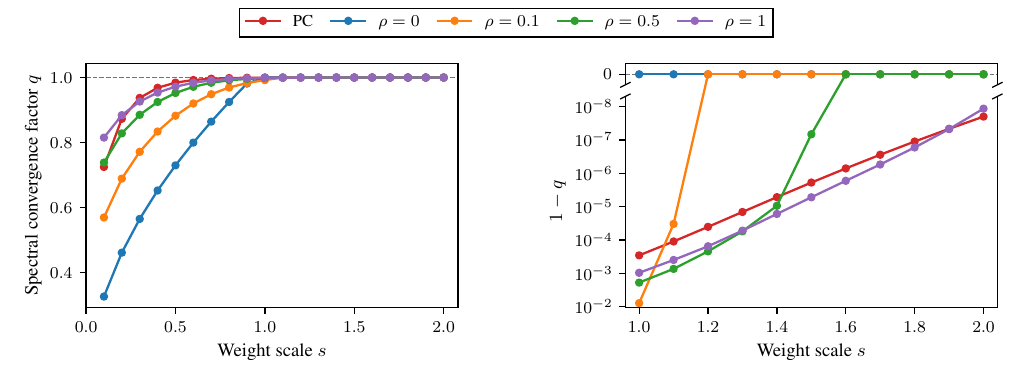}
\caption{Effect of $\rho$ on the optimal spectral convergence factor in Gaussian random linear networks with $L=20$, $n=128$, and $r=10$. At each $s$, all methods use the same randomly sampled network. Left: $q$ as a function of the weight scale $s$. Right: $1-q$ for $s\geq1$, shown on a reversed logarithmic scale, with zero displayed separately above the axis break. We report $q=1$ when no positive step size yields inference convergence.}
\label{fig:app_rho_spectral}
\end{figure}

\paragraph{Empirical effects on convergence.}
To further examine this variant of Fenchel-PC, we empirically evaluate how $\rho$ affects the convergence region and inference convergence speed. Figure~\ref{fig:app_rho_spectral} compares PC with Fenchel-PC at $\rho\in\{0,0.1,0.5,1\}$, where $\rho=0$ corresponds to the original dynamics. We use Gaussian random linear networks with $L=20$, $n=128$, and $r=10$. At each $s$, all methods use the same randomly sampled network, and we compute their respective optimal spectral convergence factors.

In the left panel, the original dynamics with $\rho=0$ achieve the smallest spectral convergence factor for $0<s<1$. Increasing $\rho$ increases this factor and therefore slows asymptotic inference convergence. Nevertheless, it extends the convergence region of the original Fenchel-PC dynamics, allowing inference to converge at weight scales $s>1$. The right panel displays $1-q$ on a logarithmic scale to distinguish convergence factors close to one. Larger values of $\rho$ yield broader convergence regions in these networks. The variants can also achieve faster inference convergence than PC, but achieving this advantage requires selecting $\rho$ according to $s$.

These results illustrate a trade-off between convergence region and speed. The additional local coupling can restore inference convergence while preserving PC's equilibrium neural states, but does not uniformly improve convergence speed.

\section{Inference Convergence Experiments}
\label{app:inference_experiments}

\subsection{Experimental Setup}
\label{app:trajectory_setup}

This section describes the experimental setup for Section~\ref{sec:inference_convergence}, where we examine the convergence, convergence speed, and signal propagation of Fenchel-PC in practical networks. The experimental protocol is adapted from ePC \citep{goemaere2026epc}.

We study linear and nonlinear fully connected networks.
The linear networks connect the experiments to our theoretical
analysis, while the nonlinear networks provide a more realistic
setting for evaluating inference.
Both networks are pretrained on MNIST using backpropagation
to approximate network conditions encountered during training.
After pretraining, we freeze the weights and run inference
with PC and Fenchel-PC on the same inputs, using identical
feedforward initialization.

Before the main inference runs, we evaluate candidate step sizes
separately for PC and Fenchel-PC and select the one that yields
the fastest inference for each method.
Specifically, we first run inference for a prescribed number
of steps and then average the PC free energy $F$
over an iteration window.
We use the median of these time-averaged values across inputs
to compare candidate step sizes, taking the lowest median
to indicate the fastest inference.
For Fenchel-PC, $F$ is evaluated from the neural states
$\boldsymbol{z}$, with prediction errors computed as $z_i-\mu_i$.
Averaging over the window reduces sensitivity to transient
fluctuations in $F$.

We assess whether Fenchel-PC converges to PC's equilibrium state using two criteria. Throughout a final observation window, the changes between successive inference steps must remain small, and the states must remain close to PC's equilibrium states. Together, these criteria check whether the states have converged and whether the resulting equilibrium agrees with that of PC.

The experimental settings are summarized below.
\begin{itemize}
\item \textbf{Network architecture.} Both networks have an input dimension of 784, 19 hidden layers of width 128, and an output dimension of 10, giving 20 layers in total. The linear network has no biases. The nonlinear network uses GELU hidden activations, a sigmoid output, and biases.

\item \textbf{Weight initialization.} Weight entries are sampled independently as $(W_l)_{ab}\sim\mathcal N(0,s/n_{l-1})$, where $n_{l-1}$ is the preceding layer's width. We use $s=0.7$ for the linear network and $s=1$ for the nonlinear network. The larger initial weights in the nonlinear network are intended to compensate for the attenuation introduced by GELU. Biases are initialized to zero.

\item \textbf{Pretraining.} Both networks are pretrained on MNIST for two epochs using backpropagation, Adam, MSE loss, and a batch size of 64. The weight learning rate is $10^{-3}$ for the linear network and $3\times10^{-4}$ for the nonlinear network.

\item \textbf{State initialization.} In both methods, neural states $\boldsymbol{z}$ are initialized by a feedforward pass, and the hidden error-neuron states $\boldsymbol\epsilon$ are initially zero.

\item \textbf{Input samples.} We use 64 randomly selected MNIST images as inputs, with their corresponding class labels as targets.

\item \textbf{Step-size selection.} The candidates are 21 logarithmically spaced values in $[0.03,0.5]$ for PC and in $[0.1,1.5]$ for Fenchel-PC. For the linear network, PC runs for 1024 inference steps and Fenchel-PC for 128 steps. Both methods then average $F$ over a 128-step window. For the nonlinear network, PC runs for 4096 steps and Fenchel-PC for 256 steps, followed by averaging $F$ over a 256-step window. For each candidate step size, this produces an average $F$ for each of the 64 inputs. We take the median of these 64 averages as the value of $F$ used to evaluate that candidate and select the step size with the lowest $F$. For the linear network, the selected step size is approximately $0.3774$ for PC and $0.9993$ for Fenchel-PC. For the nonlinear network, it is approximately $0.1868$ for PC and $0.9993$ for Fenchel-PC.

\item \textbf{Inference.} Both methods use forward Euler updates without momentum. All dynamical states are updated synchronously using quantities from the current inference step. The recorded inference trajectories cover 16,384 steps.

\item \textbf{Equilibrium states and convergence assessment.} In the linear network, PC's equilibrium states are computed by solving $\nabla_{\boldsymbol{z}}F=0$. In the nonlinear network, PC's equilibrium states are obtained after 524,288 PC steps at the selected step size. The final root-mean-square (RMS) value of $\nabla_{\boldsymbol{z}}F$ is $4.84\times10^{-13}$, confirming that PC has reached equilibrium. We assess the convergence of Fenchel-PC over its final 1024 inference steps. If the RMS state change between successive steps, divided by the step size, remains at most $10^{-8}$ throughout this window, we classify the sample as converged. If its RMS difference from PC's equilibrium state also remains at most $10^{-6}$ throughout the window, we classify it as having converged to the same equilibrium as PC.
\end{itemize}

\subsection{Supplementary Experiments}
\label{app:sample_convergence}

This section presents supplementary experiments extending the inference convergence study in Section~\ref{sec:inference_convergence}. These experiments examine the convergence of error-neuron states and the evolution of weight updates during inference.

\begin{figure}[t]
\centering
\includegraphics[width=\linewidth]{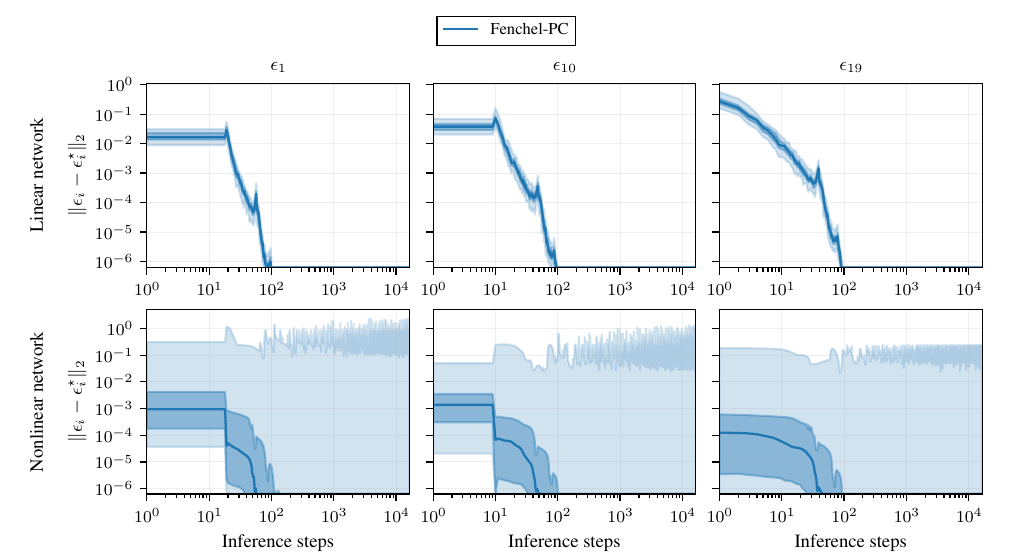}
\caption{Layerwise error-neuron convergence of Fenchel-PC in 20-layer linear (top) and nonlinear (bottom) networks. From left to right, the columns show hidden layers near the input, in the middle of the network, and near the output. Solid curves show the median distance to PC's equilibrium error-neuron states across 64 samples at each inference step; dark and light shaded regions indicate the interquartile range and the min--max range, respectively.}
\label{fig:app_error_convergence}
\end{figure}

\paragraph{Convergence of error-neuron states.}
Fenchel-PC treats error-neuron states as independent dynamical variables. In theory, their equilibrium values coincide with the corresponding error-neuron states of PC. Building on the neural-state convergence analysis in Section~\ref{sec:inference_convergence}, we additionally record error-neuron states during inference to examine their convergence empirically. Figure~\ref{fig:app_error_convergence} shows the distances $\|\epsilon_i-\epsilon_i^\star\|_2$, where $\epsilon_i^\star$ denotes PC's corresponding equilibrium error-neuron state.

In the linear network, the error-neuron states of all 64 samples
converge to PC's equilibrium error-neuron states.
In the nonlinear network, the median distances and interquartile
ranges decrease rapidly, while the min--max ranges reveal
persistent deviations for some samples.
The 7 nonconvergent samples are the same as in the neural-state
experiment.

\begin{figure}[p]
\begingroup
\centering
\includegraphics[width=\linewidth]{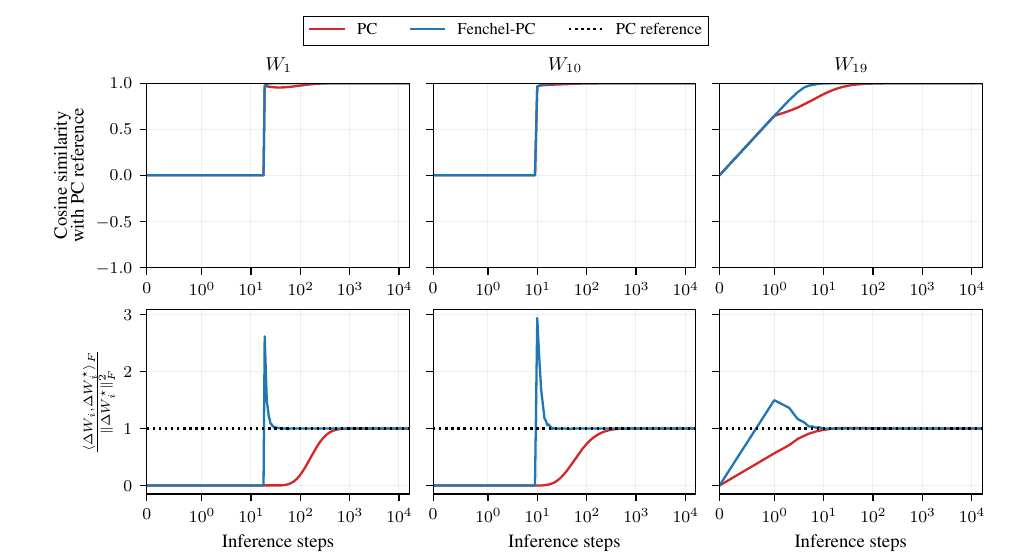}
\caption{Weight updates during inference in a 20-layer linear network. From left to right, the columns show $W_1$, $W_{10}$, and $W_{19}$. Top: cosine similarity with the PC reference updates. Bottom: normalized update components along the PC reference directions. Updates are averaged over 64 samples. Dotted lines indicate the reference value of one.}
\label{fig:app_linear_weight_updates}
\par
\endgroup
\vspace{\floatsep}
\begingroup
\centering
\includegraphics[width=\linewidth]{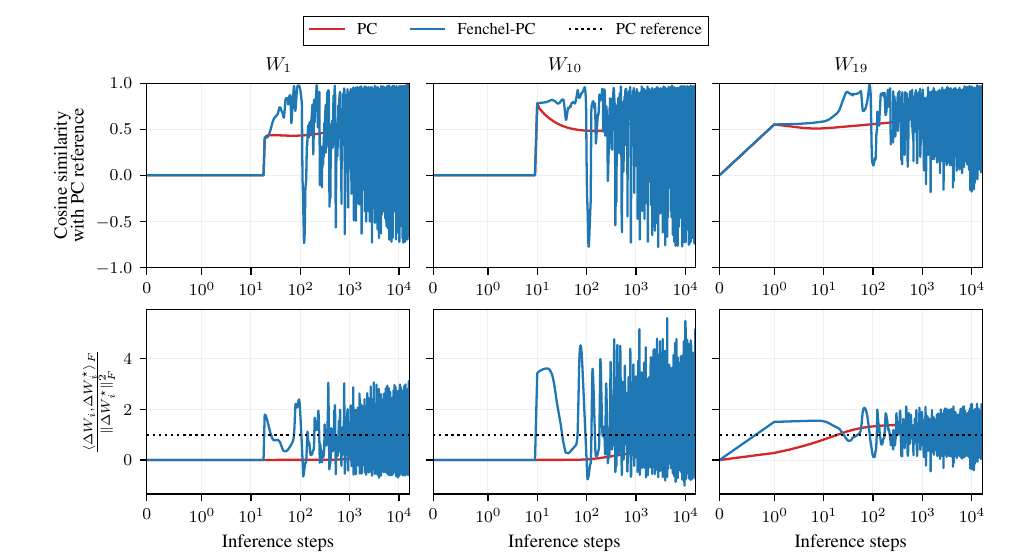}
\caption{Weight updates during inference in a 20-layer nonlinear network. From left to right, the columns show $W_1$, $W_{10}$, and $W_{19}$. Top: cosine similarity with the PC reference updates. Bottom: normalized update components along the PC reference directions. Updates are averaged over 64 samples. Dotted lines indicate the reference value of one.}
\label{fig:app_nonlinear_weight_updates}
\par
\endgroup
\end{figure}

\paragraph{Weight updates during inference.}
As a supplementary experiment, we examine how the inference dynamics of Fenchel-PC affect weight updates. At each inference step, we compute the weight updates of PC and Fenchel-PC from their current states and compare them with the PC reference updates computed at PC's equilibrium. These updates are used only for analysis and are not applied to the weights.

Let $\Delta W_i$ denote the batch-averaged update at the current inference step and $\Delta W_i^\star$ the PC reference update. We measure directional agreement using cosine similarity,
\begin{equation}
\frac{\langle\Delta W_i,\Delta W_i^\star\rangle_{\mathrm{F}}}{\|\Delta W_i\|_{\mathrm{F}}\|\Delta W_i^\star\|_{\mathrm{F}}},
\label{eq:app_update_cosine}
\end{equation}
and the update component along the reference direction, normalized by the reference update magnitude,
\begin{equation}
\frac{\langle\Delta W_i,\Delta W_i^\star\rangle_{\mathrm{F}}}{\|\Delta W_i^\star\|_{\mathrm{F}}^2}.
\label{eq:app_update_projection}
\end{equation}
Here, $\langle\cdot,\cdot\rangle_{\mathrm{F}}$ and $\|\cdot\|_{\mathrm{F}}$ denote the Frobenius inner product and norm, respectively. Both metrics equal one when the update matches the PC reference update. Cosine similarity is plotted as zero when the current update is zero. Figures~\ref{fig:app_linear_weight_updates} and~\ref{fig:app_nonlinear_weight_updates} show these metrics for the linear and nonlinear networks, respectively.

In the linear network, PC updates align closely with the reference direction soon after feedback reaches each layer (Figure~\ref{fig:app_linear_weight_updates}, top). Despite this directional agreement, their components along the reference direction are initially small, especially in earlier layers, and require many inference steps to approach the reference values (Figure~\ref{fig:app_linear_weight_updates}, bottom). Fenchel-PC produces larger update components earlier, with transient overshoots, and approaches the PC reference updates in fewer steps.

In the nonlinear network, Fenchel-PC updates remain positively aligned with the PC reference updates over an early inference window, before pronounced oscillations develop in both their directions and update components (Figure~\ref{fig:app_nonlinear_weight_updates}). This window spans approximately 20--100 inference steps, corresponding to the commonly used PC inference budget of roughly $L$--$5L$ steps \citep{ICLR2025_581df42e,casnici2026acceleratedpredictivecodingnetworks,goemaere2026epc}.
In practice, Fenchel-PC's weight updates can thus remain
broadly aligned with PC's equilibrium updates.
After prolonged inference, the nonconvergent samples may dominate the weight updates, leading to oscillations.

\subsection{Sequential Fenchel-PC}
\label{app:sequential_inference}

Fenchel-PC also admits a sequential implementation for
conventional computers. This implementation applies the
Euler updates associated with \cref{eq:fenchel_local_dynamics}
layer by layer, first updating neural states from input
to output, then updating error-neuron states in the reverse
order. Each update uses the latest available states.
One complete forward--backward sweep counts as one inference
step. Each such step has the same theoretical computational
cost as a synchronous Fenchel-PC step.
Since this implementation requires an ordered layerwise
schedule, we study it here as an extension to the synchronous
formulation.

We extend the inference convergence experiments in
Section~\ref{sec:inference_convergence} by adding sequential
Fenchel-PC to evaluate its inference speed.
The experimental setup follows
Appendix~\ref{app:trajectory_setup}.
For sequential Fenchel-PC, we shorten the step-size scoring
windows to steps 3--5 in the linear network and steps 6--11
in the nonlinear network to distinguish early convergence.
The selected step sizes are approximately $0.7622$ for the
linear network and $0.9993$ for the nonlinear network.

\begin{figure}[t]
\centering
\includegraphics[width=\linewidth]{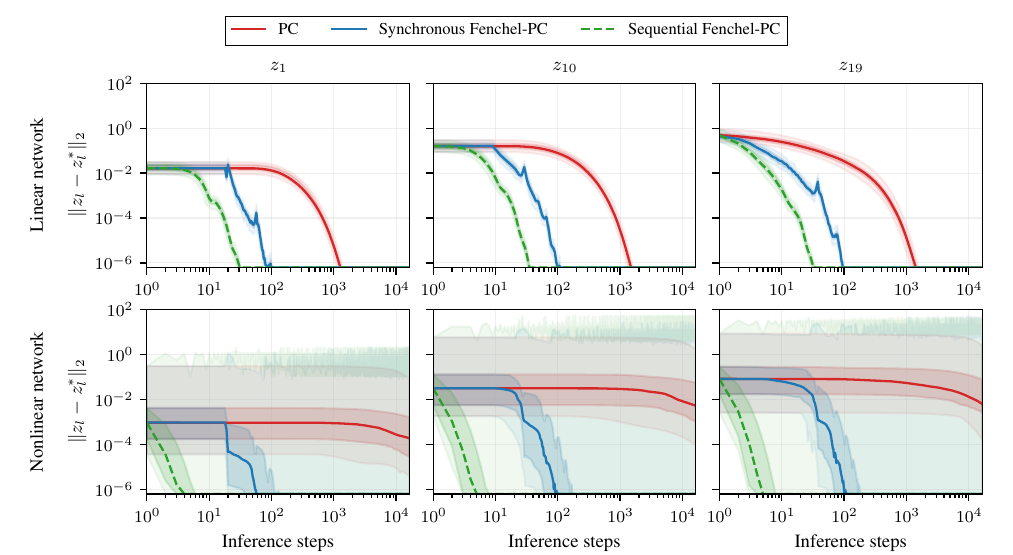}
\caption{
Inference convergence of PC, synchronous Fenchel-PC, and
sequential Fenchel-PC in 20-layer linear (top) and nonlinear
(bottom) networks.
The columns show hidden layers 1, 10, and 19.
Curves show the median distances to PC's equilibrium states
across 64 samples at each inference step.
Dark and light shaded regions indicate the interquartile
and min--max ranges, respectively.
For sequential Fenchel-PC, one step comprises a forward
neural-state sweep and a backward error-neuron sweep.
}
\label{fig:app_sequential_convergence}
\end{figure}

Figure~\ref{fig:app_sequential_convergence} shows that
sequential Fenchel-PC requires fewer inference steps than
synchronous Fenchel-PC.
With a median distance threshold of $10^{-6}$ at all three
displayed layers, it requires 34 steps in the linear network
and 5 steps in the nonlinear network.
Synchronous Fenchel-PC requires 96 and 99 steps, respectively.
The ordered sweeps allow signals to propagate across the
network within one inference step, reducing the initial
propagation delays visible in the synchronous trajectories.
In the linear network, sequential Fenchel-PC converges to
PC's equilibrium states for all 64 samples.
In the nonlinear network, it converges to PC's equilibrium
states for 55 of the 64 samples.

\section{Details of the Classification Experiments}
\label{app:classification_experiments}

\subsection{Experimental Setup}
\label{app:classification_setup}

This section describes the experimental settings for the classification experiments in Section~\ref{sec:classification_experiments}. We use the benchmark tasks, architectures, and evaluation procedure of PCX \citep{ICLR2025_581df42e} as a reference. We compare Fenchel-PC, PC, and BP using both mean squared error (MSE) and cross-entropy losses. For PC and BP in the MLP and VGG settings, we use the best hyperparameters released with PCX without tuning. PC and Fenchel-PC use the same number of inference steps within each setting, allowing their classification performance to be compared under a matched inference iteration budget.

\paragraph{Architectures.}
We use a four-layer MLP for MNIST and Fashion-MNIST, VGG-5 for CIFAR-10, and VGG-5, VGG-7, and ResNet-18 for CIFAR-100. The MLP contains three hidden layers of width 128 followed by a linear classification layer.

The VGG architectures use $3\times3$ convolutions with stride 1, with an activation function after each convolution. Their convolutional settings are summarized in Table~\ref{tab:classification_architectures}. Each pooling operation is $2\times2$ max pooling with stride 2. A single linear classification layer follows the final convolutional stage. Neither VGG architecture uses batch normalization.

\begin{table}[htbp]
\centering
\caption{Architectural settings of the VGG models. Pooling locations indicate the convolutional layers after which max pooling is applied, with layer indices starting at 1.}
\label{tab:classification_architectures}
\small
\begin{tabular}{lccc}
\toprule
Architecture & Convolutional output channels & Padding by convolutional layer & Pooling locations \\
\midrule
VGG-5 & 128, 256, 512, 512 & 1, 1, 1, 1 & 1, 2, 3, 4 \\
VGG-7 & 128, 128, 256, 256, 512, 512 & 1, 1, 1, 0, 1, 0 & 1, 3, 5 \\
\bottomrule
\end{tabular}

\end{table}

ResNet-18 begins with a $3\times3$ convolution with stride 1 and 64 output channels, followed by four residual stages with channel widths $64,128,256,512$. Each stage contains two residual blocks. Each block combines a residual branch containing two $3\times3$ convolutions with a shortcut. Convolutions in the residual branch are preceded by activation functions and followed by batch normalization. In stage 1, both blocks use stride 1 for both convolutions and identity shortcuts. In stages 2--4, the first block uses strides 2 and 1 for its first and second convolutions, respectively, together with a $1\times1$ shortcut projection with stride 2. The second block uses stride 1 for both convolutions and an identity shortcut. After the final residual stage, the network applies an activation function, global average pooling, and a linear classification layer.

For PC and Fenchel-PC, each residual block is represented by two successive local prediction maps. The output of each map contains concatenated residual and shortcut components, both of which are updated as neural states during inference. Consequently, under synchronous updates, signals require two inference steps to propagate through both the residual branch and the shortcut branch. We use the default PyTorch parameter initialization for all architectures.

\paragraph{Data preprocessing.}
Images are converted to floating-point values in $[0,1]$ and normalized using the channel means and standard deviations listed in Table~\ref{tab:classification_normalization}.

\begin{table}[htbp]
\centering
\caption{Fixed channel-wise normalization parameters.}
\label{tab:classification_normalization}
\small
\begin{tabular}{lcc}
\toprule
Dataset & Mean & Standard deviation \\
\midrule
MNIST and Fashion-MNIST & 0.5 & 0.5 \\
CIFAR-10 & (0.4914, 0.4822, 0.4465) & (0.2023, 0.1994, 0.2010) \\
CIFAR-100 & (0.5071, 0.4867, 0.4408) & (0.2675, 0.2565, 0.2761) \\
\bottomrule
\end{tabular}

\end{table}

For CIFAR-10 and CIFAR-100, training images are randomly flipped horizontally with probability $0.5$ and randomly cropped to $32\times32$ after four-pixel zero-padding on each side. We do not augment MNIST or Fashion-MNIST. Validation and test images undergo normalization without augmentation.

During hyperparameter search, 10\% of the official training set is held out for validation. The same split is used for all algorithms. After hyperparameter selection, each model is trained from scratch on the full official training set and evaluated on the official test set.

\paragraph{Training and inference.}
All algorithms use AdamW with a batch size of 128. The training budget is 25 epochs for MLPs and 50 epochs for VGG and ResNet models. During the first 10\% of the scheduled training updates, the weight learning rate increases linearly from its initial value to $1.1$ times that value. It then decreases according to a cosine schedule, reaching $0.1$ times its initial value at the end of the schedule.

Inference is performed for each input in a batch. For both methods, hidden neural states are initialized by a feedforward pass. Fenchel-PC also initializes its hidden error-neuron states to zero. All state updates use quantities from the current inference step and are applied simultaneously. Inference step sizes and momentum coefficients are selected separately for the two algorithms. After inference, weight gradients are computed from the inferred states and averaged over the batch for a single optimizer update.

For PC and Fenchel-PC on ResNet-18, batch normalization uses batch statistics during inference and updates its running statistics only during the subsequent weight-learning computation.

\paragraph{Hyperparameter search.}
We use the PC and BP hyperparameters released with PCX for the MLP and VGG settings. We tune Fenchel-PC in all settings and PC and BP on ResNet-18. Each search uses a tree-structured Parzen estimator (TPE) to evaluate 50 configurations, including 15 initial random trials. Table~\ref{tab:classification_search_space} summarizes the search spaces.

\begin{table}[htbp]
\centering
\caption{Hyperparameter search spaces. Weight learning rates, weight decay, and inference step sizes are searched on logarithmic scales. The candidate values of $T$ apply only to the PC search on ResNet-18.}
\label{tab:classification_search_space}
\small
\begin{tabular}{lccc}
\toprule
Hyperparameter & BP & PC & Fenchel-PC \\
\midrule
Initial weight learning rate & $[3\times10^{-5},3\times10^{-4}]$ & $[10^{-5},3\times10^{-4}]$ & $[10^{-5},3\times10^{-4}]$ \\
Weight decay & $[10^{-5},10^{-2}]$ & $[10^{-5},10^{-2}]$ & $[10^{-5},10^{-2}]$ \\
Inference step size & --- & $[0.01,0.5]$ & $[0.01,0.5]$ \\
Inference momentum & --- & $\{0,0.05,\ldots,1\}$ & $\{0,0.05,\ldots,1\}$ \\
Inference steps $T$ & --- & $\{12,18,24,30\}$ & Same as PC \\
Activation function & \shortstack{ReLU, Leaky ReLU,\\GELU, Hardtanh} & \shortstack{Leaky ReLU, GELU,\\Hardtanh} & \shortstack{Leaky ReLU, GELU,\\Hardtanh} \\
\bottomrule
\end{tabular}

\end{table}

Leaky ReLU uses a negative slope of $0.01$, and Hardtanh uses the interval $[-1,1]$.

In each setting, we use PC's inference step count $T$ for Fenchel-PC
and keep it fixed when tuning the other hyperparameters.
Table~\ref{tab:classification_inference_steps} lists the shared step
counts used in the final training runs.

\begin{table}[htbp]
\centering
\caption{Inference step counts shared by PC and Fenchel-PC.}
\label{tab:classification_inference_steps}
\small
\begin{tabular}{lcc}
\toprule
Architecture and dataset & MSE & Cross-entropy \\
\midrule
MLP, MNIST & 8 & 5 \\
MLP, Fashion-MNIST & 5 & 5 \\
VGG-5, CIFAR-10 & 7 & 8 \\
VGG-5, CIFAR-100 & 7 & 12 \\
VGG-7, CIFAR-100 & 12 & 11 \\
ResNet-18, CIFAR-100 & 18 & 24 \\
\bottomrule
\end{tabular}

\end{table}

We apply early stopping during hyperparameter search. BP training stops when validation Top-1 accuracy does not improve for three consecutive epochs. PC and Fenchel-PC training stops when the epoch-average training free energy $F$ does not improve for three consecutive epochs. Improvement is measured against the best value attained so far. In each search, we select the configuration with the highest validation Top-1 accuracy attained during training.

\paragraph{Evaluation.}
Classification accuracy is evaluated using a feedforward pass. We retrain each selected configuration with five random seeds for the full training budget and report the mean and standard deviation of test accuracy. We report Top-1 accuracy for all datasets and additionally report Top-5 accuracy for CIFAR-100. For each run, we use the highest test accuracy attained during training; Top-1 and Top-5 accuracies are selected separately.

\subsection{Inference Time and Training Runtime}
\label{app:computational_cost}

We report inference times and total runtimes for the classification settings in Section~\ref{sec:classification_experiments}, supporting the comparison of computational costs between Fenchel-PC and PC. All measurements use a single NVIDIA RTX A5000 GPU and the configurations described in Appendix~\ref{app:classification_setup}.

\paragraph{Inference time.}
We use the selected hyperparameters and newly initialized networks to measure inference time. After an untimed warm-up run, we perform five measurements, each on a different batch. Each measurement covers $T$ inference steps, excluding state initialization. We divide the measured time by the batch size and the number of inference steps to obtain the inference time per sample per step.

Table~\ref{tab:classification_inference_timing} reports the mean and standard deviation over five measurements. Across these settings, Fenchel-PC's runtime per inference step ranges from approximately 8\% lower to 23\% higher than that of PC. The additional runtime of Fenchel-PC relative to PC may arise from extra elementwise operations and momentum updates for error-neuron states.

\begin{table}[htbp]
\centering
\caption{Inference time per sample per step (\textmu{}s), reported as mean $\pm$ standard deviation over five measurements.}
\label{tab:classification_inference_timing}
\small
\begin{tabular}{lcccc}
\toprule
Loss & \multicolumn{2}{c}{Mean Squared Error} & \multicolumn{2}{c}{Cross-Entropy} \\
\cmidrule(lr){2-3}\cmidrule(lr){4-5}
Training algorithm & Fenchel-PC & PC & Fenchel-PC & PC \\
\midrule
\multicolumn{5}{l}{MLP} \\
MNIST & $9.52^{\pm 0.98}$ & $9.96^{\pm 0.69}$ & $12.26^{\pm 0.37}$ & $12.30^{\pm 1.49}$ \\
Fashion-MNIST & $9.04^{\pm 0.42}$ & $8.24^{\pm 0.28}$ & $10.09^{\pm 1.03}$ & $11.01^{\pm 0.97}$ \\
\midrule
\multicolumn{5}{l}{VGG-5} \\
CIFAR-10 & $40.80^{\pm 0.70}$ & $38.61^{\pm 1.48}$ & $40.96^{\pm 1.01}$ & $38.60^{\pm 1.14}$ \\
CIFAR-100 & $37.37^{\pm 1.77}$ & $39.76^{\pm 1.63}$ & $42.95^{\pm 13.78}$ & $38.13^{\pm 0.86}$ \\
\midrule
\multicolumn{5}{l}{VGG-7} \\
CIFAR-100 & $51.18^{\pm 1.02}$ & $45.67^{\pm 0.40}$ & $52.84^{\pm 4.24}$ & $45.89^{\pm 0.87}$ \\
\midrule
\multicolumn{5}{l}{ResNet-18} \\
CIFAR-100 & $306.09^{\pm 4.37}$ & $249.74^{\pm 5.51}$ & $303.91^{\pm 0.35}$ & $248.54^{\pm 3.28}$ \\
\bottomrule
\end{tabular}
\end{table}

\paragraph{Total runtime.}
We measure the elapsed time of one complete training run, covering all training epochs and the test evaluation after each epoch. Dataset loading and saving results to disk are excluded. Table~\ref{tab:classification_runtime} reports the mean and standard deviation over five random seeds. Across the classification settings, the total runtime of Fenchel-PC ranges from approximately 2\% lower to 23\% higher than that of PC.

\begin{table}[htbp]
\centering
\caption{Total runtime (minutes) of the classification experiments, reported as mean $\pm$ standard deviation over five random seeds.}
\label{tab:classification_runtime}
\small
\begin{tabular}{lcccccc}
\toprule
Loss & \multicolumn{3}{c}{Mean Squared Error} & \multicolumn{3}{c}{Cross-Entropy} \\
\cmidrule(lr){2-4}\cmidrule(lr){5-7}
Training algorithm & Fenchel-PC & PC & BP & Fenchel-PC & PC & BP \\
\midrule
\multicolumn{7}{l}{MLP} \\
MNIST & $4.19^{\pm 0.06}$ & $3.87^{\pm 0.10}$ & $0.87^{\pm 0.02}$ & $3.32^{\pm 0.06}$ & $2.89^{\pm 0.07}$ & $0.92^{\pm 0.02}$ \\
Fashion-MNIST & $3.24^{\pm 0.05}$ & $2.91^{\pm 0.06}$ & $0.87^{\pm 0.03}$ & $3.30^{\pm 0.07}$ & $2.94^{\pm 0.02}$ & $0.90^{\pm 0.02}$ \\
\midrule
\multicolumn{7}{l}{VGG-5} \\
CIFAR-10 & $21.54^{\pm 0.05}$ & $19.04^{\pm 0.04}$ & $3.99^{\pm 0.01}$ & $23.73^{\pm 0.07}$ & $20.91^{\pm 0.02}$ & $4.04^{\pm 0.02}$ \\
CIFAR-100 & $15.62^{\pm 0.00}$ & $15.84^{\pm 0.01}$ & $3.52^{\pm 0.01}$ & $23.24^{\pm 0.01}$ & $23.73^{\pm 0.04}$ & $3.51^{\pm 0.00}$ \\
\midrule
\multicolumn{7}{l}{VGG-7} \\
CIFAR-100 & $41.33^{\pm 0.22}$ & $33.52^{\pm 0.22}$ & $4.33^{\pm 0.07}$ & $38.30^{\pm 0.08}$ & $31.45^{\pm 0.12}$ & $4.39^{\pm 0.03}$ \\
\midrule
\multicolumn{7}{l}{ResNet-18} \\
CIFAR-100 & $259.47^{\pm 0.43}$ & $216.92^{\pm 0.09}$ & $11.66^{\pm 0.01}$ & $340.15^{\pm 0.40}$ & $283.09^{\pm 0.04}$ & $11.67^{\pm 0.01}$ \\
\bottomrule
\end{tabular}
\end{table}

\subsection{Classification Accuracy at Matched Training Times}
\label{app:learning_curves}

We provide supplementary learning curves for the classification experiments in Section~\ref{sec:classification_experiments} to examine whether the accuracy advantage of Fenchel-PC over PC persists at matched training times. For this comparison, we select the experimental setting using ResNet-18 on CIFAR-100 with cross-entropy loss.

\begin{figure}[htbp]
\centering
\includegraphics[width=\linewidth]{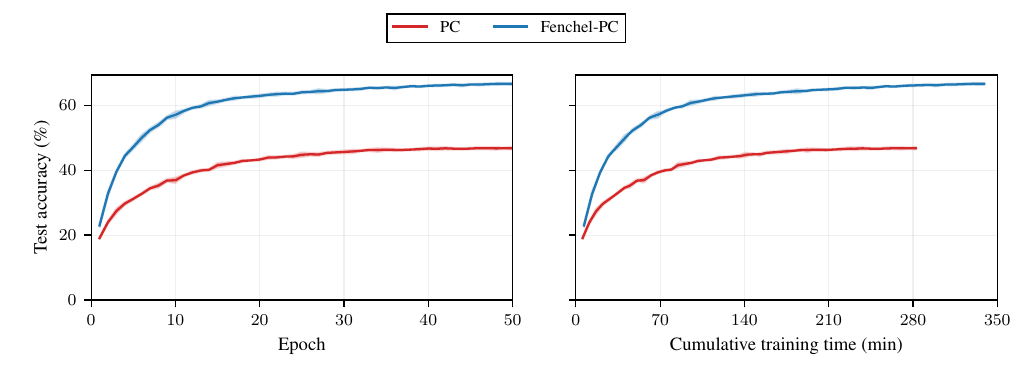}
\caption{Learning curves of PC and Fenchel-PC for ResNet-18 on CIFAR-100 with cross-entropy loss. Left: test Top-1 accuracy against epochs. Right: test Top-1 accuracy against cumulative training time. Solid lines show the mean over five random seeds, and shaded regions indicate $\pm 1$ standard deviation.}
\label{fig:app_learning_curves}
\end{figure}

Figure~\ref{fig:app_learning_curves} shows test accuracy against epochs and cumulative training time. Cumulative training time is calculated by summing the recorded training times through each epoch, excluding test evaluation. Fenchel-PC maintains a clear accuracy advantage over PC at matched training times.

\subsection{Comparison with Related Work}
\label{app:reported_accuracy_comparison}

Table~\ref{tab:reported_accuracy_comparison} compares the
classification accuracies of Fenchel-PC, ePC, and Meta-PCN.
The ePC and Meta-PCN results are taken directly from
their respective papers \citep{goemaere2026epc,ha2026stable}.
Architectural details and training protocols differ across studies.
We therefore report each study's BP baseline alongside its
corresponding method to provide a reference for performance
under that study's settings.

\begin{table}[htbp]
\centering
\caption{
Test Top-1 accuracy (\%) with cross-entropy loss,
reported as mean $\pm$ standard deviation over
five random seeds.
Each pair of columns reports a method and the BP baseline
from the same study.
}
\label{tab:reported_accuracy_comparison}
\small
\begin{tabular}{lcccccc}
\toprule
& \multicolumn{2}{c}{Fenchel-PC study}
& \multicolumn{2}{c}{ePC study}
& \multicolumn{2}{c}{Meta-PCN study} \\
\cmidrule(lr){2-3}
\cmidrule(lr){4-5}
\cmidrule(lr){6-7}
Dataset and architecture
& Fenchel-PC & BP
& ePC & BP
& Meta-PCN & BP \\
\midrule
CIFAR-10, VGG-5
& $87.57^{\pm 0.19}$ & $87.96^{\pm 0.23}$
& $88.27^{\pm 0.18}$ & $87.95^{\pm 0.29}$
& $85.64^{\pm 0.22}$ & $83.91^{\pm 0.24}$ \\
CIFAR-100, VGG-5
& $60.83^{\pm 0.21}$ & $61.10^{\pm 0.08}$
& $63.39^{\pm 0.25}$ & $63.83^{\pm 0.15}$
& $55.18^{\pm 0.23}$ & $51.73^{\pm 0.24}$ \\
CIFAR-100, VGG-7
& $59.46^{\pm 0.12}$ & $59.79^{\pm 0.16}$
& $58.62^{\pm 0.20}$ & $65.14^{\pm 0.29}$
& $55.49^{\pm 0.49}$ & $51.52^{\pm 0.82}$ \\
CIFAR-100, ResNet-18
& $66.70^{\pm 0.29}$ & $73.04^{\pm 0.25}$
& $69.47^{\pm 0.32}$ & $71.46^{\pm 0.32}$
& $53.14^{\pm 0.30}$ & $53.16^{\pm 0.43}$ \\
\bottomrule
\end{tabular}
\end{table}

On ResNet-18, Fenchel-PC exhibits a larger accuracy gap
relative to BP. This may be due to its preservation of
the original PC inference objective and locality.

\end{document}